\pdfoutput=1
\documentclass[10pt,letterpaper]{article}
\ifdefined\pdfminorversion\pdfminorversion=7\relax\fi
\usepackage{arxiv}
\usepackage[T1]{fontenc}
\usepackage[scaled=0.92]{inconsolata}
\usepackage{graphicx}
\usepackage{subcaption}
\usepackage{amsmath,amssymb,bm}
\usepackage{booktabs,array,tabularx,multirow}
\usepackage{enumitem}
\usepackage{float,placeins}
\usepackage{algorithm,algpseudocode}
\usepackage[table]{xcolor}
\usepackage[numbers,sort&compress]{natbib}

\AtBeginDocument{\raggedbottom}

\definecolor{aTwoOGainBlue}{HTML}{2F5D8A}

\definecolor{esqaBest}{HTML}{A8C9DF}
\definecolor{esqaSecond}{HTML}{D8E6F0}

\newcommand{\esqabest}[1]{%
    \cellcolor{esqaBest}\textbf{#1}%
}
\newcommand{\esqasecond}[1]{%
    \cellcolor{esqaSecond}\underline{#1}%
}

\usepackage[pagebackref,breaklinks,colorlinks,linkcolor=blue!40!black,citecolor=blue!40!black,urlcolor=blue!50!black]{hyperref}
\usepackage[capitalize,noabbrev]{cleveref}
\hypersetup{
  hypertexnames=false,
  pdftitle={Beyond Scene Geometry: Benchmarking and Enhancing Embodied Metric Reasoning},
  pdfauthor={Zhijie Lin, Shimao Chen, Duanchu Wang, Di Wang},
  pdfsubject={Preprint}
}

\renewcommand{\shorttitle}{Beyond Scene Geometry}
\date{}
\newcommand{\codeurl}{https://github.com/liuli350/AgentRel3D}

\title{Beyond Scene Geometry: Benchmarking and Enhancing Embodied Metric Reasoning}
\author{
Zhijie Lin\textsuperscript{*} \quad
Shimao Chen\textsuperscript{*} \quad
Duanchu Wang \quad
Di Wang\textsuperscript{\textdagger}\\
Xi'an Jiaotong University\\
{\small \textsuperscript{*}Equal contribution \quad
\textsuperscript{\textdagger}Corresponding author}\\
{\small \href{\codeurl}{\expandafter\nolinkurl\expandafter{\codeurl}}}
}

\newcommand{\IntroductionTopFigure}{%
\noindent
\begin{minipage}{\textwidth}
\centering
\begin{minipage}[t]{0.57\linewidth}
  \vspace{0pt}
  \centering
  \includegraphics[width=\linewidth]{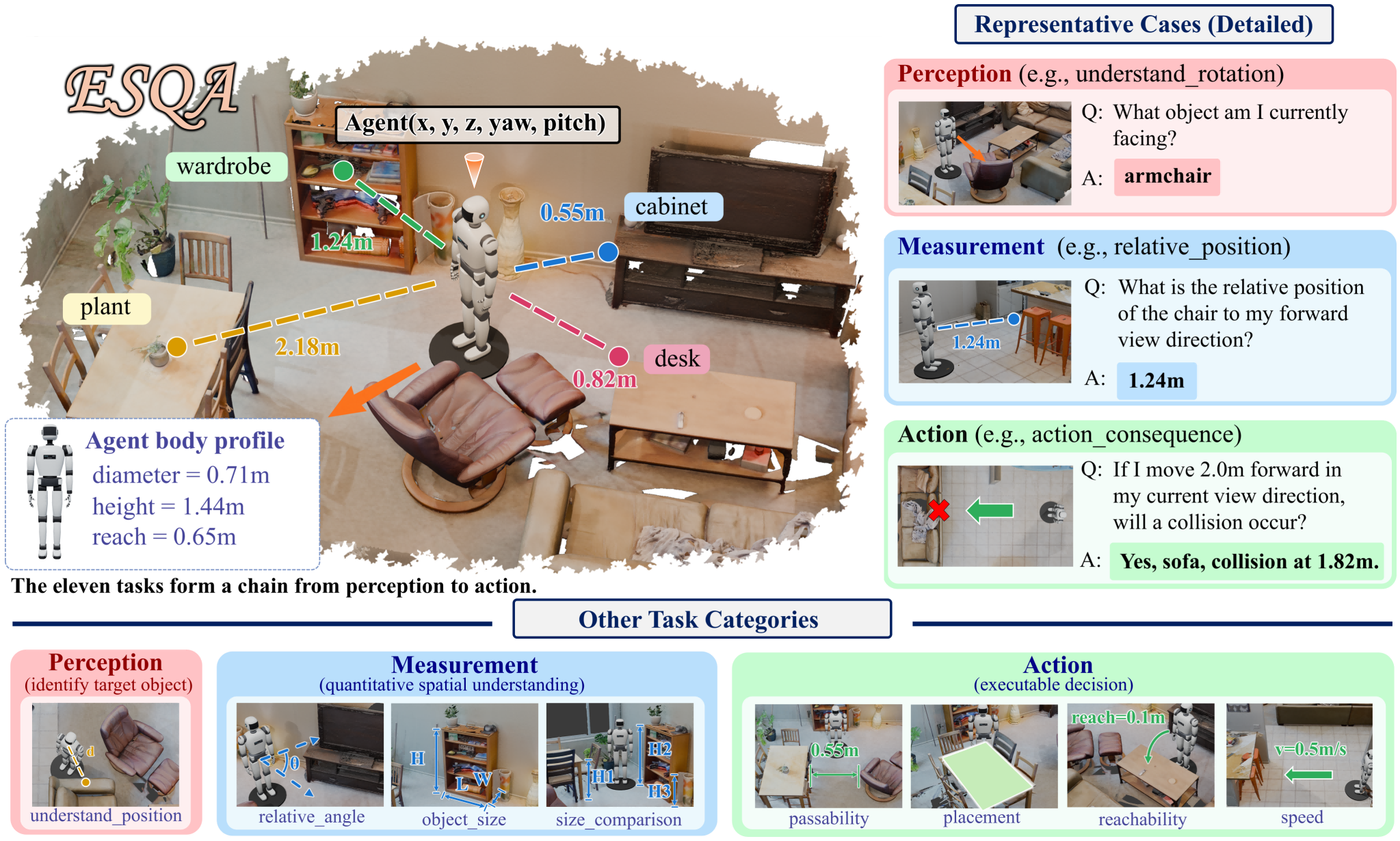}
  \par\vspace{2pt}{\small\textbf{(a)}}
\end{minipage}\hfill
\begin{minipage}[t]{0.425\linewidth}
  \vspace{0pt}
  \centering
  \includegraphics[width=\linewidth]{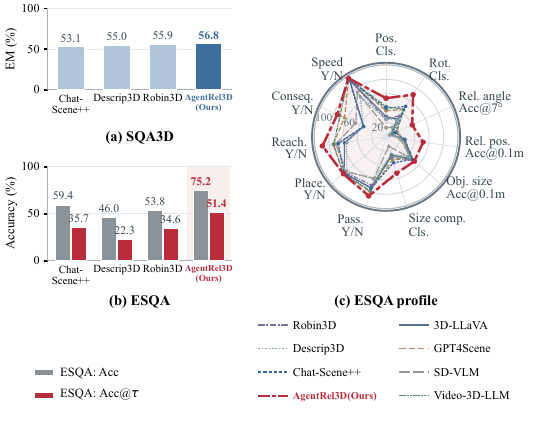}
  \par\vspace{2pt}{\small\textbf{(b)}}
\end{minipage}\par
\captionsetup{hypcap=false}
\captionof{figure}{Benchmarking and enhancing embodied metric spatial reasoning. (a) We introduce ESQA to evaluate situated perception, metric reasoning, and action-oriented geometric assessment. (b) Models score well on SQA3D's qualitative relations, but fall short on ESQA at quantifying agent-relative distance, angle, and action feasibility. EM denotes exact match; Acc measures discrete-answer accuracy, and Acc@$\tau$ measures accuracy under task-specific tolerances.}
\label{fig:intro}
\label{fig:intro_performance}
\end{minipage}\par
\vspace{9pt}%
}

\newcommand{\IntroductionText}{%

\section{Introduction}
\label{sec:introduction}

Understanding 3D scene geometry alone is insufficient for an agent to perceive and interact with its surroundings. A passage has a fixed width, yet its direction relative to an agent depends on where the agent stands and faces, while its traversability depends on the agent's body dimensions. Similarly, interacting with nearby objects requires understanding their distances and spatial relationships relative to the agent. These examples highlight a fundamental distinction between describing scene geometry and reasoning about its implications for an embodied agent. The latter requires quantitative spatial understanding grounded in the agent's situation and physical configuration.

Point-cloud-based 3D vision-language models (3D-VLMs) have made substantial progress in semantic scene understanding, object grounding, and spatial reasoning. Models such as ScanQA~\cite{azuma2022scanqa}, 3D-LLM~\cite{hong20233d}, and Chat-Scene++~\cite{huang2026chat} learn to interpret objects and their relationships, while recent approaches, including Spatial 3D-LLM~\cite{wang2025spatial} and Ground3D-LMM~\cite{harsh2026ground3d}, extend these capabilities toward quantitative geometric reasoning. Situated question answering, exemplified by SQA3D~\cite{ma2023iclr-sqa3d}, MSQA~\cite{linghu2024multi} and Real-3DQA~\cite{ma20263d}, further introduces agent position and orientation into spatial understanding. Despite these advances, existing evaluations largely emphasize scene-level geometry or qualitative spatial relationships, leaving the ability to make quantitative judgments grounded in an agent's configuration insufficiently examined.

A central challenge lies in translating scene geometry into spatial judgments that depend on the agent's configuration. The agent's pose determines the reference frame for relative directions and distances, while its physical profile determines how geometric constraints affect possible interactions. Consequently, the same scene may yield different answers as the agent's pose or embodiment changes. Crucially, correctly identifying spatial relationships or making coarse feasibility decisions does not necessarily imply an ability to quantify the underlying geometry. This distinction remains poorly captured by conventional 3D-QA evaluations, limiting their ability to diagnose the spatial reasoning capabilities needed for embodied interaction.

To address this limitation, we introduce Embodied Situated Question Answering (ESQA), a benchmark for evaluating embodied spatial reasoning in point-cloud-based 3D-VLMs. ESQA contains 170,251 questions across 11 tasks, organized into situated perception, metric reasoning, and action-oriented geometric assessment. It evaluates both coarse spatial judgments and fine-grained quantitative predictions under explicit agent situations and physical profiles. Together, these tasks expose limitations in agent-relative metric understanding that conventional spatial QA can overlook.

To support such reasoning, we further address a representation challenge in 3D-VLMs. Existing models typically encode visual input into compact features, while providing agent pose information separately. This separation leaves agent--object geometric relationships to be inferred implicitly during language reasoning. We therefore propose SelfRel-a2o, a self-supervised approach that learns geometric representations from object's location and agent poses for object-level model. Through geometry-preserving transformation consistency and pose-conditioned geometric reconstruction, SelfRel-a2o learns spatial representations that are integrated into object features via query-wise feature modulation~\cite{perez2018film}, enhancing their capacity for situated metric reasoning.

Experiments on ESQA reveal substantial limitations in existing 3D-VLMs, with the strongest competing models achieving only 16.40\% and 26.76\% threshold accuracy on relative-angle and relative-position estimation. Our resulting model, AgentRel3D, improves these accuracies to 39.93\% and 52.10\%, respectively, with further gains on geometry-dependent action judgments. SelfRel-a2o also consistently benefits multiple object-centric 3D-VLM backbones on established situated QA benchmarks~\cite{ma2023iclr-sqa3d,ma20263d,linghu2024multi} and generalizes to robot-captured 3D environments~\cite{ambrosio2023robot}.

Our main contributions are threefold:
\begin{itemize}
    \item We introduce ESQA, a benchmark for systematically evaluating situated perception, metric reasoning, and action-oriented geometric assessment in 3D scenes.
    \item We propose SelfRel-a2o, a self-supervised agent--object geometric representation learning approach that enhances object-centric 3D-VLMs with agent-relative spatial geometric information.
    \item Extensive experiments demonstrate substantial improvements on ESQA and consistent generalization across situated QA benchmarks, model backbones, and real-world reconstructed scenes.
\end{itemize}
}

\begin{document}
\maketitle

\begin{abstract}

Understanding a 3D scene alone does not tell an embodied agent what it can safely do. Such judgments require interpreting geometric quantities relative to the agent's pose and, where relevant, its physical attributes. Existing evaluations cover quantitative scene geometry and qualitative relations from a given pose, leaving quantitative judgments grounded in the agent's configuration insufficiently examined. We introduce Embodied Situated Question Answering (ESQA), a benchmark of 170,251 questions in ScanNet scenes, with eleven tasks spanning situated perception, metric reasoning, and action-oriented geometric assessment. Each question specifies a numerical agent pose and, where needed, physical attributes, so that judgments depend on the agent's configuration as well as the scene. To support this reasoning, we address the separation between object-level visual features and the agent's pose, which is typically supplied as text for subsequent language-model reasoning. We propose SelfRel-a2o, which learns agent--object geometric representations through self-supervised consistency under joint scene--agent transformations and pose-conditioned reconstruction, then uses them for query-wise modulation of the corresponding visual features. On ESQA, our model improves pose-dependent measurement and action judgments, reaching relative-angle and relative-position threshold accuracies of 39.93\% and 52.10\%, 23.53 and 25.34 percentage points above the respective strongest competitors. SelfRel-a2o also consistently improves multiple object-level backbones on established situated question answering benchmarks and retains its benefits on robot-captured scenes without target-domain fine-tuning.

\end{abstract}

\IntroductionTopFigure

\IntroductionText

\section{Related Work}
\label{sec:related}

\subsection{Spatial Reasoning in 3D-VLMs}
\label{sec:related_models}
3D-VLMs connect 3D scene representations to LLMs. 3D-LLM~\cite{hong20233d} lifts multi-view image features into 3D; object-level models such as Chat-3D~\cite{wang2025chat}, LEO~\cite{huang2024embodied}, Chat-Scene~\cite{huang2024chat}, and Chat-Scene++~\cite{huang2026chat} represent a scene as per-object tokens; 3D-LLaVA~\cite{deng20253d}, Video-3D LLM~\cite{zheng2025video}, and GPT4Scene~\cite{qi2026gpt4scene} explore superpoint- and video-based inputs.
Robin3D~\cite{kang2025robin3d}, Spatial 3D-LLM~\cite{wang2025spatial}, Ground3D-LMM~\cite{harsh2026ground3d}, Descrip3D~\cite{xue2026descrip3d}, and 3D-SLIM~\cite{jeon2026masking} strengthen spatial reasoning through robust instruction tuning, spatial representation, spatial grounding, caption-guided feature augmentation, and attention masking, respectively, and SpatialVLM~\cite{chen2024spatialvlm}, SpatialRGPT~\cite{cheng2024spatialrgpt}, and SD-VLM~\cite{chen2026sd} study metric estimation from images.

These models typically encode the scene independently of the agent a question refers to. Among models for situated reasoning, most pass the agent's situation to the LLM as text, while SIG3D~\cite{man2024situational} re-encodes visual tokens from an estimated situation, MSR3D~\cite{linghu2024multi} transforms object coordinates into the agent's frame, and Spartun3D~\cite{zhang2025spartun3d} aligns 3D features with situated descriptions; all target semantic situated questions. SelfRel-a2o instead learns agent--object relations through self-supervision and uses them to modulate object features for metric reasoning.

\subsection{Situated Question Answering}
\label{sec:related_sqa}
Point-cloud~\cite{dai2017scannet}~\cite{yeshwanth2023scannet++} question answering begins with the scene itself. ScanQA~\cite{azuma2022scanqa} asks about indoor scans with no observer present. Situated question answering then writes the agent into the question. SQA3D~\cite{ma2023iclr-sqa3d} specifies in text where the agent stands and faces, so the pose enters only as an anchor marking where to look, not as a physical body moving in the environment. An anchor can say what lies to the left or ahead, but not the distance and angle to nearby objects, nor whether the body can pass as it moves forward. Later benchmarks keep this anchor. MSQA~\cite{linghu2024multi} provides location and orientation as input and asks how to move next, yet the answer is still a clock direction or a near, middle, or far bin, and what moves has no physical extent. Real-3DQA~\cite{ma20263d} shows that such scores can come from language shortcuts and fail when the viewpoint changes. VSI-Bench~\cite{yang2025thinking} and SpaCE-10~\cite{gong2026space10} measure distance, size, and spatial relations of the scene itself, but ask about the scene rather than an agent acting in it.

In situated benchmarks, the agent is a viewpoint without physical extent, and answers are mostly object categories, attributes, counts, or qualitative directions. ESQA keeps the situated setting and makes it embodied and metric, the agent has a numeric pose and body profile, answers include quantities in physical units, and questions ask whether actions are feasible for that body.

\begin{figure}[t]
    \centering
    \begin{subfigure}[t]{0.56\columnwidth}
        \centering
        \includegraphics[width=\linewidth]{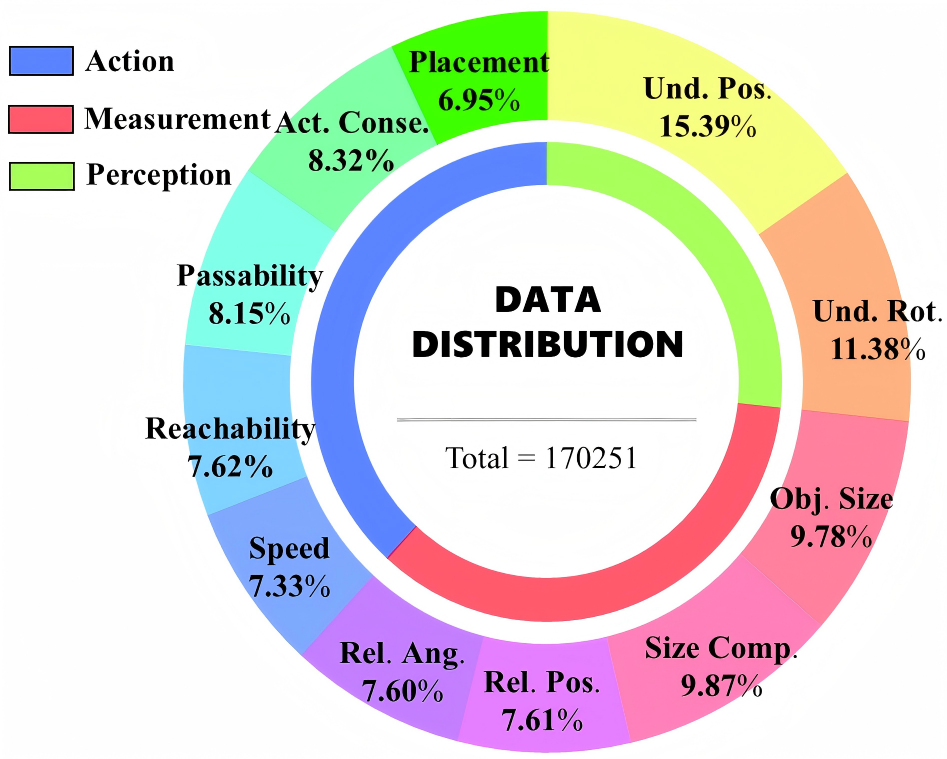}
        \caption{}
        \label{fig:task_distribution}
    \end{subfigure}
    \hfill
    \begin{subfigure}[t]{0.4\columnwidth}
        \centering
        \includegraphics[width=\linewidth]{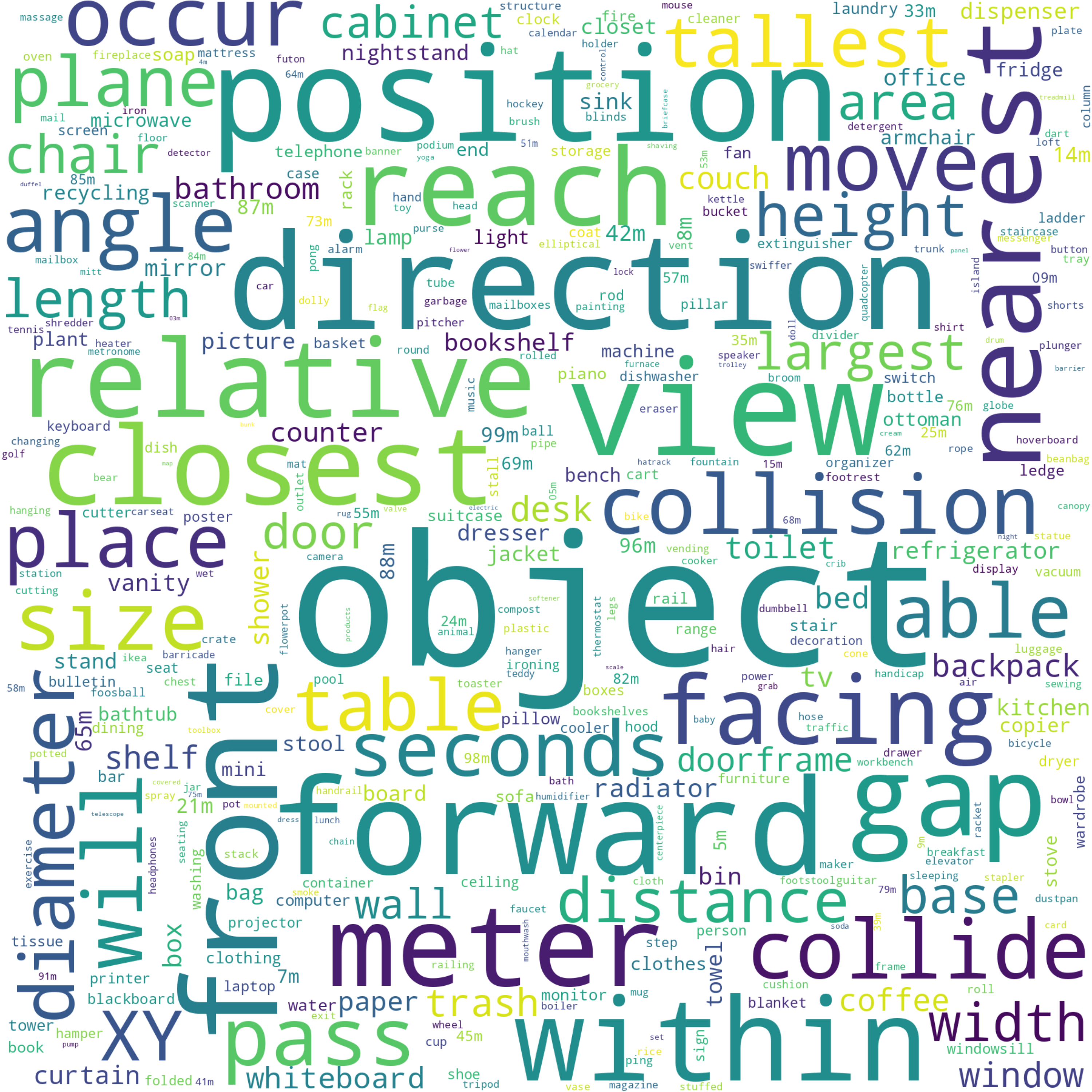}
        \caption{}
        \label{fig:question_wordcloud}
    \end{subfigure}
    \caption{(a) Distribution of samples across three task categories and eleven sub-tasks. (b) Frequency of words in the questions.}
\end{figure}

\begin{figure}[!t]
  \centering
  \includegraphics[width=0.9\linewidth]{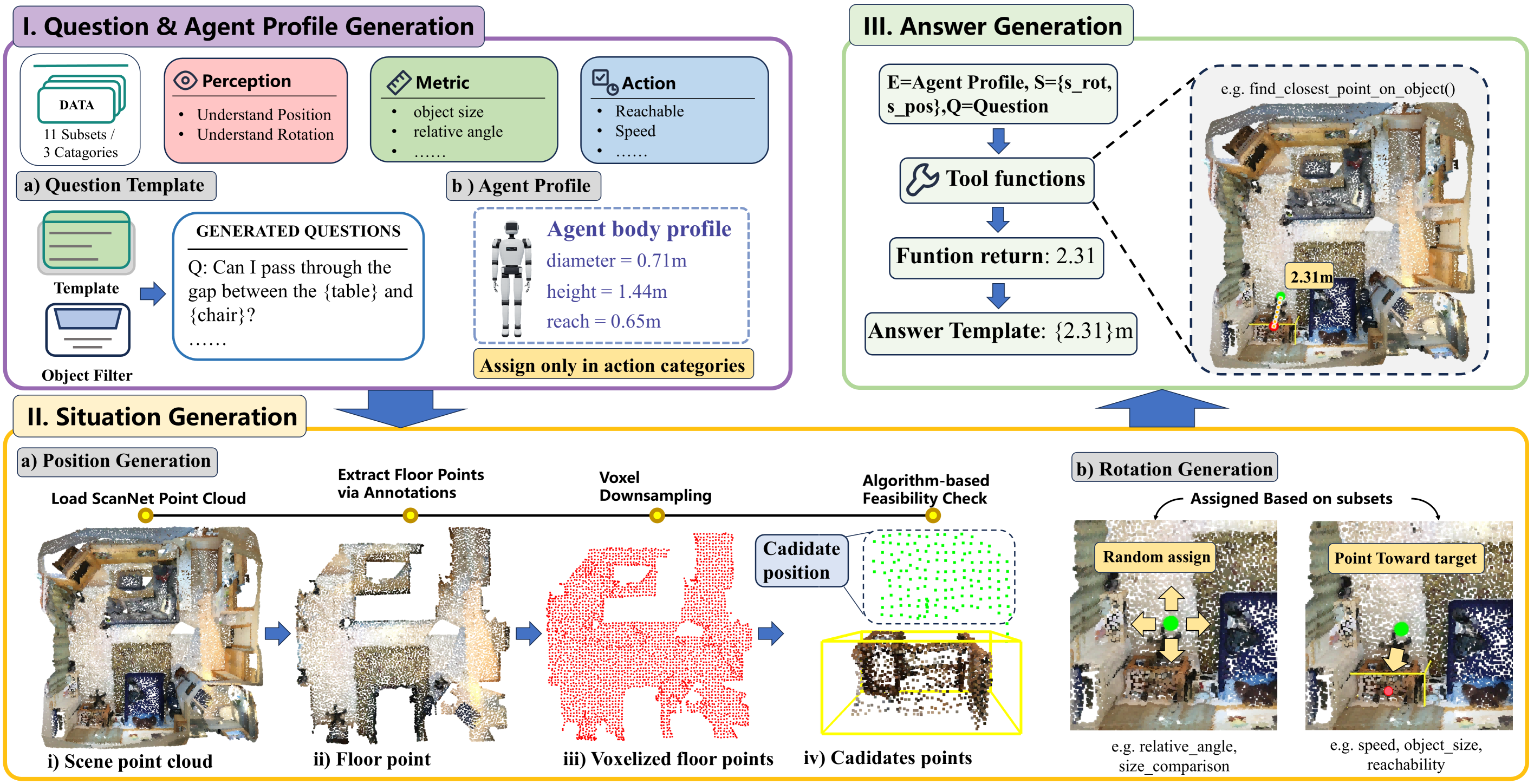}
  \caption{Data generation pipeline of our ESQA. The framework consists of three stages: (I) Question and Agent Profile Generation, which generates questions from predefined templates and specifies the agent's physical profile; (II) Situation Generation, which generates feasible situations using algorithms; and (III) Answer Generation, which invokes tool functions to obtain geometric results and converts them into natural-language answers using predefined answer templates.}
  \label{fig:dataset_generation}
\end{figure}

\section{ESQA Benchmark}
\label{sec:datasets}

ESQA contains 170{,}251 questions over 1513 ScanNet~\cite{dai2017scannet} scenes and extends the situated setting of SQA3D~\cite{ma2023iclr-sqa3d} from semantic to metric, agent-specific questions. Each instance is a tuple $(S,e,s,q,a)$, consisting of the scene point cloud $S$, an agent profile $e$ (body diameter, height, reach, and speed), the agent pose $s=(s_{\mathrm{pos}},s_{\mathrm{rot}})$, i.e., a position $(x,y,z)$ and a yaw and pitch in the scene frame, a question $q$, and its answer $a$. Unlike SQA3D, which describes the situation in text, we give the pose numerically, as a robot would obtain it from its own localization, so ambiguity in a textual situation cannot affect metric answers. Because $a$ depends on $e$ and $s$ as well as on $S$, the same question in the same scene can have different answers for different agents or poses, and answering such questions therefore requires measuring the scene from the agent's position and body, not only recognizing objects.

\subsection{Task Definition}
ESQA organizes 11 tasks into three categories to evaluate embodied spatial reasoning, progressing from perception to measurement and then to action. This design distinguishes coarse spatial understanding from the ability to quantify and apply agent-relative geometry. Fig.~\ref{fig:task_distribution} illustrates the data distribution across tasks, while Fig.~\ref{fig:question_wordcloud} presents a word cloud of the questions. 

Perception includes \textbf{Understand Position} and \textbf{Understand Rotation}, which require identifying the object nearest to the agent and the object indicated by its current heading, respectively, to assess whether the agent's pose can be correctly grounded in the scene. Measurement is designed to evaluate the model's ability to localize target objects and perform precise geometric measurements. It comprises \textbf{Object Size}, \textbf{Size Comparison}, \textbf{Relative Position}, and \textbf{Relative Angle}. The first two assess object dimensions and size comparisons of objects within 1 m of the agent, while the latter two estimate the position and angle of the nearest reachable point on a target object relative to the agent.

Action aims to evaluate whether the model can reason about the executability and potential consequences of a given action by integrating scene geometry with the agent's configuration. It comprises \textbf{Speed}, \textbf{Reachability}, \textbf{Passability}, \textbf{Action Consequence}, and \textbf{Placement}, which respectively require the model to determine whether the agent can reach a target point within a specified time, whether a target point is reachable, whether the agent can pass through a specified narrow passage, whether a collision occurs during the agent's motion, and whether a specified region satisfies the conditions for object placement. By examining both feasibility decisions and numerical geometric thresholds, these tasks assess whether models can apply quantitative spatial understanding to action-related judgments. 

\subsection{Data Generation}
\label{sec:Data Generation}

We primarily perform data annotation using scripts, with the overall pipeline illustrated in Fig.~\ref{fig:dataset_generation}. For each subtask, we first generate questions using predefined templates and specify the corresponding physical parameters of the agent. We then algorithmically sample candidate poses for the agent. The candidate positions are sampled from the floor instances of each scene and filtered through validity checks (e.g., ensuring that a candidate point does not lie inside any object bounding box). The agent's rotation is determined by the task. For tasks that require the agent to face a target object, its orientation is set toward the corresponding object; for other tasks, a random orientation is assigned. Finally, given the agent's pose, physical parameters, and the target objects involved in the question, we invoke predefined geometric computation functions to obtain the numerical values required for answer generation. These values are then inserted into the corresponding answer templates. Further details of the annotation procedure and representative QA examples are provided in the supplementary material.

\subsection{Evaluation Metrics}
\label{sec:metrics}

\noindent\textbf{Acc.} For discrete answers, i.e., an object category or a binary decision (Yes/No or Collision/Not), we report the proportion of samples whose answer matches the ground truth.

\noindent\textbf{Acc@$\tau$.} For numerical answers, we report the proportion of samples whose error is within a tolerance $\tau=7^\circ$ for angles, $\tau=0.1\,\mathrm{s}$ for time, $\tau=0.1\,\mathrm{m}$ for distances and object sizes. For \emph{placement}, a predicted region is correct if its IoU with the ground-truth region is at least $0.25$.

\noindent\textbf{MAE and NMAE.} For numerical answers, we also report the mean absolute error in the unit of the task. To aggregate errors across units, we normalize each task MAE by a fixed scale $s_t$ and average with equal task weight, $\mathrm{NMAE}=\frac{1}{|\mathcal{T}|}\sum_{t\in\mathcal{T}}\frac{\mathrm{MAE}_t}{s_t}$, where $s_t{=}180^\circ$ for angular tasks and $s_t{=}1$ for meter- and second-valued tasks.

\subsection{REAL-500}
\label{sec:real500}

To test transfer beyond ScanNet's handheld captures, we introduce REAL-500, 500 evaluation samples built on Robot@Home2 scenes~\cite{ambrosio2023robot}. The dataset was captured in five apartments by a mobile robot equipped with four RGB-D cameras and a 2D laser scanner. Incomplete surfaces and occlusions can impair object proposals, visual features, and estimated object centers and extents. REAL-500 therefore tests whether metric and action reasoning generalize to robot-acquired observations.
\section{Method}
\label{sec:method}

\begingroup
\setlength{\abovedisplayskip}{3pt}
\setlength{\belowdisplayskip}{3pt}
\setlength{\abovedisplayshortskip}{2pt}
\setlength{\belowdisplayshortskip}{2pt}
\begin{figure}[t]
  \centering
  \includegraphics[width=0.95\textwidth]{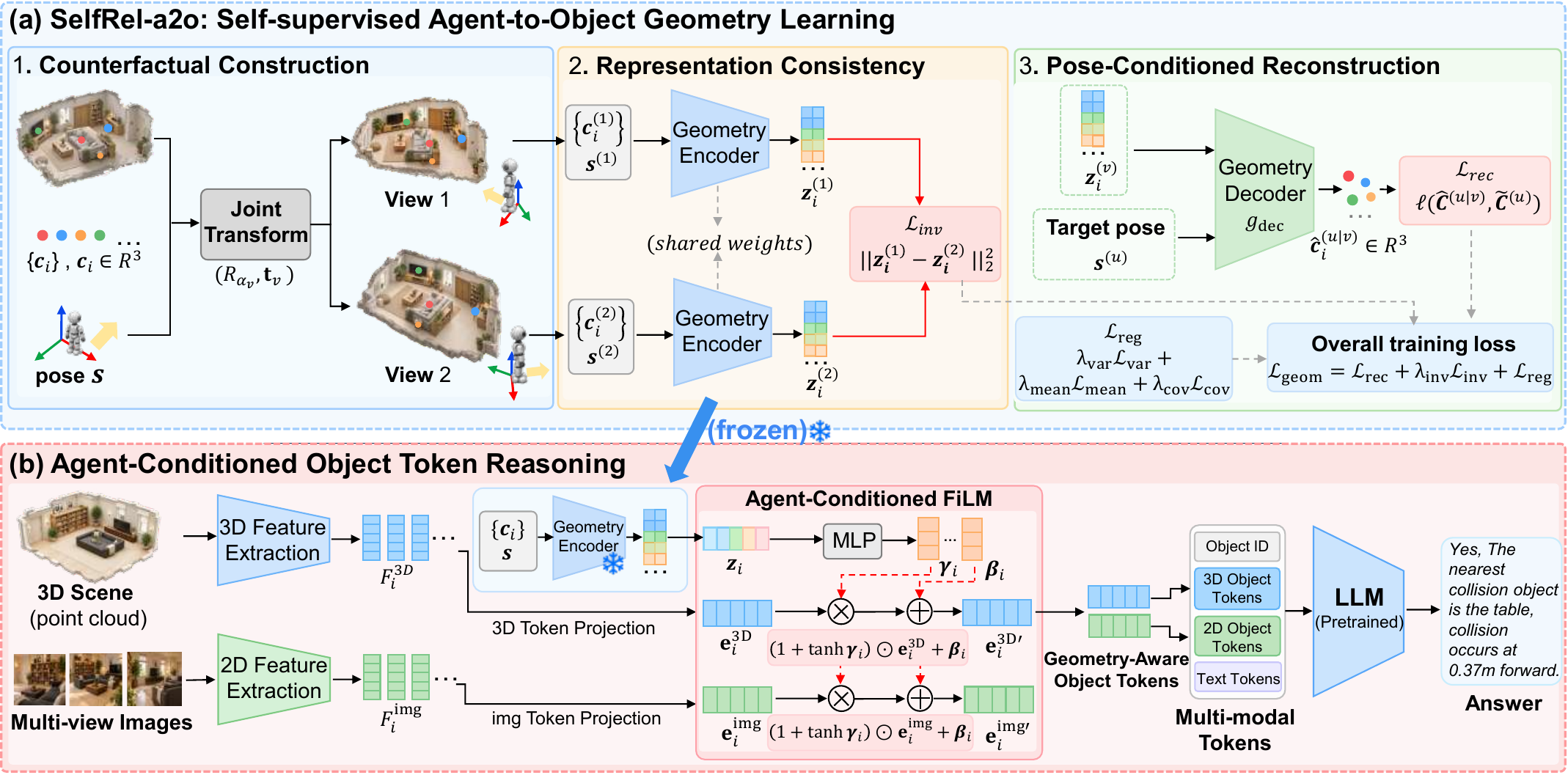}
  \caption{Overview of SelfRel-a2o. (a) Self-supervised agent-to-object geometry representation learning through counterfactual construction, representation consistency, and pose-conditioned reconstruction. (b) Agent-Conditioned Object Token Reasoning, where the learned relational codes condition the corresponding 3D and image features through FiLM before language-model reasoning.}
  \label{fig:method}
\end{figure}

Object-level 3D-VLMs compute the token of each object once per scene, in the scene frame, and the agent's pose reaches the LLM only as text in the prompt. To answer an ESQA question, the LLM must therefore perform the change of frame from scene to agent by itself for every object involved, which is where current models are particularly weak (\cref{fig:intro}(b)).
\textbf{SelfRel-a2o} moves this step into the visual representation (\cref{fig:method}), it learns for each object a latent code of its geometric relation to the current agent (\cref{sec:geom_learning}) and uses this code to modulate the object's features before they reach the LLM (\cref{sec:modulation}).

We represent a scene as object-level query slots extracted by a CLASP-trained~\cite{chen2024grounded} CompetitorFormer~\cite{wang2026competitorformer}. Each slot contains a 3D feature, an image feature pooled from DINOv2~\cite{oquab2024dinov} within projected instance masks across views, and a mask-derived center $\mathbf c_i$. SelfRel-a2o leaves this extractor unchanged. Task-relevant physical attributes are supplied through the prompt to specify the agent's capabilities and constraints. Extractor details are in the supplementary material.
\subsection{Self-supervised Agent-to-Object Geometry Learning}
\label{sec:geom_learning}

As the agent moves, its pose changes, and so does its spatial relation to each object. The change is regular, fixed by the object's location and the agent's pose and independent of the world frame. We store it in a latent code for each object. Because the regularity is geometric, the code can be learned without language or answer labels by asking it to agree across world frames of the same relation. Agreement alone does not keep the metric position the questions need for angles and distances, so the code is also trained to recover that position from the agent's pose.

\paragraph{Geometry representation.}
The geometry encoder (the geometry encoder in \cref{fig:method}) takes the world-coordinate center $\mathbf c_i$ of slot $i$ and the agent pose
\begin{equation*}
  \mathbf{s}=
  [x_a,y_a,z_a,\cos\theta,\sin\theta,\cos\phi,\sin\phi],
\end{equation*}
where $\mathbf p_a=(x_a,y_a,z_a)$ is the agent's 3D position and $\theta$ and $\phi$ are its yaw and pitch, written as sine--cosine pairs so that the encoding is continuous in the angles.
Two MLPs embed the center and the pose separately. Because the pose sets the reference against which every object position is read, it acts as a condition shared by all objects, so we use the pose embedding to produce channel-wise scales and shifts that modulate each object's position embedding,
\begin{equation}
  \mathbf{z}_i = f_{\mathrm{out}}\Big[
  (1+\tanh\boldsymbol{\gamma}(\mathbf s))
  \odot f_{\mathrm{loc}}(\mathbf c_i)
  +\boldsymbol{\beta}(\mathbf s)
  \Big],
\tag{1}
\end{equation}
where $f_{\mathrm{loc}}$ encodes the center,
$\boldsymbol{\gamma}(\mathbf s)$ and
$\boldsymbol{\beta}(\mathbf s)$ are the pose-conditioned modulation
parameters, and $f_{\mathrm{out}}$ maps the result to the latent code.

\paragraph{Counterfactual views and representation consistency.}
To make the code relational, we place the same physical situation in two world frames. For each view $v\in\{1,2\}$, we sample a rigid motion, apply it jointly to the scene and the agent, and restrict it to a vertical-axis rotation $R_{\alpha_v}$ and a 3D translation $\mathbf t_v$, which preserves the direction of gravity and hence the meaning of pitch:
\begin{equation}
\begin{aligned}
  \mathbf{c}_i^{(v)} &= R_{\alpha_v}\mathbf{c}_i+\mathbf{t}_v, &
  \mathbf{p}_a^{(v)} &= R_{\alpha_v}\mathbf{p}_a+\mathbf{t}_v,\\
  \theta^{(v)} &= \theta+\alpha_v, &
  \phi^{(v)} &= \phi.
\end{aligned}
\tag{2}
\end{equation}
The two views are counterfactual, with the same agent-relative distances and bearings, so the codes of each slot are trained to agree:
\begin{equation}
  \mathcal{L}_{\mathrm{inv}}
  =
  \frac{1}{N_{\mathrm{valid}}d_z}
  \sum_{i=1}^{N_{\mathrm{valid}}}
  \left\|\mathbf{z}_i^{(1)}-\mathbf{z}_i^{(2)}\right\|_2^2,
\tag{3}
\end{equation}
where $d_z$ is the code dimension and $N_{\mathrm{valid}}$ is the number of valid slots.

\paragraph{Pose-conditioned reconstruction.}

Consistency alone may admit a degenerate solution, because a constant code is perfectly invariant and says nothing about where objects are. We therefore also require that a code, together with an agent pose, suffices to recover the object's position. Given a source view $v$ and a target view $u$, a decoder \(g_{\mathrm{dec}}\) predicts the target-view center from the source code and the target agent pose only, $\hat{\mathbf c}_i^{(u|v)}=g_{\mathrm{dec}}(\mathbf z_i^{(v)},\mathbf s^{(u)})$.
For $u\neq v$, the target frame is known only through $\mathbf s^{(u)}$, so the decoder succeeds only if $\mathbf z_i^{(v)}$ encodes the object's position relative to the agent and a code computed in one frame can therefore be read in another, which is the sense in which the code is complete.
The targets $\tilde{\mathbf c}_i^{(u)}$ are the target-view centers under a fixed coordinate scaling, and we average the loss over all four source--target combinations:
\begin{equation}
  \mathcal L_{\mathrm{rec}}
  =
  \frac{1}{4}
  \sum_{v=1}^{2}\sum_{u=1}^{2}
  \ell\left(
  \hat{\mathbf C}^{(u|v)},\tilde{\mathbf C}^{(u)}
  \right),
\tag{4}
\end{equation}
where $\hat{\mathbf C}^{(u|v)}$ and $\tilde{\mathbf C}^{(u)}$
collect the predicted and target centers in the same slot order,
and $\ell$ is the Smooth L1 loss averaged over valid slots
and coordinate dimensions.

\paragraph{Joint objective.}
If only consistency and reconstruction are imposed, dimensions of the code may collapse or duplicate one another, so we additionally regularize the code distribution with mean, variance, and covariance penalties~\cite{bardes2022vicreg} that control feature scale and reduce redundancy across dimensions. The overall objective is
\begin{equation}
  \mathcal{L}_{\mathrm{geom}}
  =\mathcal{L}_{\mathrm{rec}}
  +\lambda_{\mathrm{inv}}\mathcal{L}_{\mathrm{inv}}
  +\lambda_{\mathrm{var}}\mathcal{L}_{\mathrm{var}}
  +\lambda_{\mathrm{mean}}\mathcal{L}_{\mathrm{mean}}
  +\lambda_{\mathrm{cov}}\mathcal{L}_{\mathrm{cov}},
  \tag{5}
\end{equation}
where each \(\lambda\) weights its loss term. After pretraining, the encoder is frozen.

\subsection{Object-wise Geometric Feature Modulation}
\label{sec:modulation}

Different objects stand in different relations to the agent, so each object's features are conditioned on its own code rather than on a scene-level condition. A trainable FiLM~\cite{perez2018film} mapping $F_{\mathrm{FiLM}}$, separate from the modulation inside the geometry encoder, converts $\mathbf z_i$ into channel-wise scales and shifts that are applied identically to the object's 3D and image features after projection to a shared dimension:
\begin{equation}
\begin{gathered}
  (\boldsymbol{\gamma}_i,\boldsymbol{\beta}_i)
  =F_{\mathrm{FiLM}}(\mathbf{z}_i),\\
  \mathbf{e}_i^{m\prime}
  =(1+\tanh\boldsymbol{\gamma}_i)
  \odot\mathbf{e}_i^m+\boldsymbol{\beta}_i,
  \quad m\in\{\mathrm{3D},\mathrm{img}\}.
\end{gathered}
\tag{6}
\end{equation}
The modulated features keep their slot correspondence and identifiers and are fed to the LLM with the question. During downstream fine-tuning, the geometry encoder stays frozen and the FiLM mapping is trained with the host model.

\endgroup

\section{Experiments}
\label{sec:experiments}

\subsection{Experimental Setup}
\label{sec:setup}

\noindent\textbf{Models.}
AgentRel3D combines our object-level 3D-VLM backbone with SelfRel-a2o. The baseline uses the same backbone without it. Both the baseline and seven state-of-the-art comparison models receive agent poses as text~\cite{deng20253d,qi2026gpt4scene,kang2025robin3d,xue2026descrip3d,chen2026sd,zheng2025video,huang2026chat}.

\noindent\textbf{Training and evaluation.}
For the main ESQA experiments, all models are jointly fine-tuned on the complete ESQA training split and the original eleven-task training data from Chat-Scene++~\cite{huang2026chat}. We follow the task-specific evaluation protocol in Sec.~\ref{sec:metrics}.

\noindent\textbf{Implementation details.}
We train AgentRel3D on four NVIDIA A100 GPUs (40\,GB each) using PyTorch 2.2.1, CUDA 11.8, and AdamW. Geometry pretraining runs for 60 epochs with batch size 64, learning rate $10^{-3}$ (cosine-decayed to $10^{-4}$), weight decay $10^{-3}$, gradient clipping at 1.0, and seed 42. Reconstruction has unit weight; consistency ramps linearly from zero to one over the first 10 epochs. Variance, mean, and covariance weights are $0.02$, $0.001$, and $0.001$. We then discard the decoder, freeze the geometry encoder, and fine-tune downstream for 3 epochs with peak learning rate $6.4\times10^{-4}$ and effective global batch size 128. Further details are in the supplementary material.

\subsection{Main Results on ESQA}

\begin{table}[htbp]
\centering
\caption{Main results on ESQA across all eleven tasks.
Best and second-best valid scores are highlighted in dark blue with
bold text and light blue with underlined text, respectively;
$\dagger$ denotes no valid numerical pairs.}
\label{tab:esqa_main}

\footnotesize
\setlength{\tabcolsep}{1pt}
\renewcommand{\arraystretch}{1.02}

\begin{tabularx}{\textwidth}{
    @{}lc*{10}{>{\centering\arraybackslash}X}@{}
}

\multicolumn{12}{c}{
    \textbf{(a) Perception and Metric Reasoning}
}\\[2pt]

\toprule
\multirow{2.5}{*}{\textbf{Method}}
& \multirow{2.5}{*}{\textbf{Venue}}
& \textbf{Pos.}
& \textbf{Rot.}
& \multicolumn{2}{c}{\textbf{Rel. Angle}}
& \multicolumn{2}{c}{\textbf{Rel. Position}}
& \multicolumn{2}{c}{\textbf{Object Size}}
& \multicolumn{2}{c}{\textbf{Size Comparison}} \\

\cmidrule(lr){3-3}
\cmidrule(lr){4-4}
\cmidrule(lr){5-6}
\cmidrule(lr){7-8}
\cmidrule(lr){9-10}
\cmidrule(lr){11-12}

& &
Acc$\uparrow$
& Acc$\uparrow$
& {\fontsize{8}{9}\selectfont Acc@$\tau\uparrow$}
& MAE$\downarrow$
& {\fontsize{8}{9}\selectfont Acc@$\tau\uparrow$}
& MAE$\downarrow$
& {\fontsize{8}{9}\selectfont Acc@$\tau\uparrow$}
& MAE$\downarrow$
& Acc$\uparrow$
& {\fontsize{8}{9}\selectfont Acc@$\tau\uparrow$} \\

\midrule

3D-LLaVA~\cite{deng20253d}
& CVPR'25
& 28.27 & 29.12
& 6.81 & 85.050
& 23.88 & 0.320
& 46.43 & 0.297
& 26.39 & 28.42 \\

GPT4Scene~\cite{qi2026gpt4scene}
& ICLR'26
& 36.33 & 44.80
& \esqasecond{16.40} & \esqasecond{57.194}
& 23.32 & \esqasecond{0.270}
& 46.44 & 0.254
& 33.17 & 31.73 \\

Robin3D~\cite{kang2025robin3d}
& ICCV'25
& 24.35 & 34.44
& 8.48 & 87.229
& 25.80 & 0.298
& \esqasecond{51.63} & \esqasecond{0.226}
& 29.23 & 31.29 \\

Descrip3D~\cite{xue2026descrip3d}
& WACV'26
& 24.86 & 27.80
& 5.39 & 85.506
& 22.31 & 0.364
& 41.21 & 0.259
& 25.38 & 29.91 \\

SD-VLM~\cite{chen2026sd}
& NeurIPS'25
& 12.60 & 15.71
& 8.33 & 79.959
& 19.42 & 0.317
& 46.17 & 0.319
& 13.75 & 14.70 \\

Video-3D-LLM~\cite{zheng2025video}
& CVPR'25
& \esqasecond{42.08} & 45.05
& 10.18 & 79.343
& 25.80 & 0.292
& 48.46 & 0.253
& 26.86 & 25.32 \\

Chat-Scene++~\cite{huang2026chat}
& TPAMI'26
& 39.62 & \esqasecond{50.35}
& 14.43 & 66.080
& \esqasecond{26.76} & 0.276
& 48.21 & 0.250
& \esqasecond{37.50} & \esqasecond{32.89} \\

\textbf{AgentRel3D(Ours)}
&
& \esqabest{53.74} & \esqabest{69.65}
& \esqabest{39.93} & \esqabest{22.709}
& \esqabest{52.10} & \esqabest{0.148}
& \esqabest{52.01} & \esqabest{0.220}
& \esqabest{52.73} & \esqabest{41.58} \\

\bottomrule
\addlinespace[4pt]

\multicolumn{12}{c}{\textbf{(b) Action}}\\[2pt]

\toprule
\multirow{2.5}{*}{\textbf{Method}}
& \multirow{2.5}{*}{\textbf{Venue}}
& \multicolumn{2}{c}{\textbf{Passability}}
& \multicolumn{2}{c}{\textbf{Placement}}
& \multicolumn{2}{c}{\textbf{Reachability}}
& \multicolumn{2}{c}{\textbf{Action Consequence}}
& \multicolumn{2}{c}{\textbf{Speed}} \\

\cmidrule(lr){3-4}
\cmidrule(lr){5-6}
\cmidrule(lr){7-8}
\cmidrule(lr){9-10}
\cmidrule(lr){11-12}

& &
Acc$\uparrow$
& {\fontsize{8}{9}\selectfont Acc@$\tau\uparrow$}
& Acc$\uparrow$
& {\fontsize{8}{9}\selectfont Acc@$\tau\uparrow$}
& Acc$\uparrow$
& {\fontsize{8}{9}\selectfont Acc@$\tau\uparrow$}
& Acc$\uparrow$
& {\fontsize{8}{9}\selectfont Acc@$\tau\uparrow$}
& Acc$\uparrow$
& {\fontsize{8}{9}\selectfont Acc@$\tau\uparrow$} \\

\midrule

3D-LLaVA~\cite{deng20253d}
& CVPR'25
& 74.12 & 21.45
& 77.04 & 24.97
& 58.44 & 18.09
& 34.35 & 0.000$^{\dagger}$
& 93.83 & 88.48 \\

GPT4Scene~\cite{qi2026gpt4scene}
& ICLR'26
& \esqasecond{79.31} & 21.71
& 78.22 & \esqasecond{29.26}
& \esqasecond{74.34} & \esqasecond{23.26}
& 63.58 & 20.79
& 95.99 & 90.38 \\

Robin3D~\cite{kang2025robin3d}
& ICCV'25
& 70.34 & 22.70
& 75.28 & 23.71
& 68.36 & 21.58
& 34.25 & 0.000$^{\dagger}$
& 93.94 & \esqasecond{91.79} \\

Descrip3D~\cite{xue2026descrip3d}
& WACV'26
& 61.35 & 19.81
& 72.81 & 8.47
& 55.05 & 18.36
& 34.53 & 0.000$^{\dagger}$
& 66.40 & 33.18 \\

SD-VLM~\cite{chen2026sd}
& NeurIPS'25
& 60.01 & 19.52
& 74.43 & 10.98
& 70.49 & 20.69
& 46.22 & 17.73
& 73.79 & 50.99 \\

Video-3D-LLM~\cite{zheng2025video}
& CVPR'25
& 78.21 & 21.28
& \esqabest{78.72} & 25.85
& 73.59 & 22.47
& \esqasecond{70.47} & 22.74
& \esqasecond{96.68} & 90.44 \\

Chat-Scene++~\cite{huang2026chat}
& TPAMI'26
& 74.12 & \esqasecond{24.32}
& 77.39 & 26.84
& 67.13 & 21.93
& 34.69 & \esqasecond{35.45}
& 94.79 & 90.44 \\

\textbf{AgentRel3D(Ours)}
&
& \esqabest{85.78} & \esqabest{37.70}
& \esqasecond{78.47} & \esqabest{40.51}
& \esqabest{89.51} & \esqabest{62.25}
& \esqabest{74.51} & \esqabest{43.16}
& \esqabest{97.05} & \esqabest{93.23} \\

\bottomrule
\end{tabularx}
\end{table}

ESQA reveals substantial limitations in agent-relative metric reasoning. As shown in Table~\ref{tab:esqa_main}, the strongest existing models achieve only 16.40\% and 26.76\% threshold accuracy on relative-angle and relative-position estimation. A similar pattern emerges in reachability, where binary decision accuracy reaches 74.34\%, while numerical threshold accuracy is only 23.26\%. These results highlight the difficulty of quantitative spatial reasoning beyond coarse judgments, demonstrating the diagnostic value of ESQA.

AgentRel3D substantially improves these capabilities, achieving the best results on 19 of 20 metrics. The largest gains occur on pose-dependent tasks, with relative-angle and relative-position accuracies increasing by 23.53 and 25.34 percentage points, respectively. In contrast, pose-independent object-size estimation improves by only 0.38 points. Improvements also extend to action-oriented tasks, with reachability decision accuracy increasing by 15.17 points and placement localization accuracy rising from 29.26\% to 40.51\%, although binary placement accuracy remains slightly below the strongest competitor. These results demonstrate the effectiveness of SelfRel-a2o in learning agent-relative geometric representations.

\subsection{Transferability Across Object-Level Models}

\begin{table}[htbp]
\centering
\caption{Transfer results with SelfRel-a2o across object-level models on three SQA-family benchmarks. Parentheses denote within-model gains in percentage points.}
\label{tab:a2o_transfer}
\footnotesize
\setlength{\tabcolsep}{1.5pt}
\renewcommand{\arraystretch}{1.08}
\newlength{\baselineSQAwidth}
\newlength{\baselineRealwidth}
\newlength{\baselineMSRwidth}
\newcommand{\setBaselineWidths}[3]{\setbox0=\hbox{#1}\global\baselineSQAwidth=\wd0\setbox0=\hbox{#2}\global\baselineRealwidth=\wd0\setbox0=\hbox{#3}\global\baselineMSRwidth=\wd0}
\newcommand{\alignedGain}[3]{\makebox[0pt][l]{\hspace{\dimexpr-#1/2\relax}#2 \textcolor{aTwoOGainBlue}{\textbf{(#3)}}}}
\begin{tabular*}{\columnwidth}{@{\extracolsep{\fill}}>{\raggedright\arraybackslash}p{2.7cm}>{\raggedright\arraybackslash}p{2.7cm}>{\centering\arraybackslash}p{2.6cm}>{\centering\arraybackslash}p{2.6cm}>{\centering\arraybackslash}p{3.0cm}@{}}
\toprule
\multirow{2}{*}{\textbf{Model}} & \multirow{2}{*}{\textbf{Setting}} & \textbf{SQA3D} & \textbf{Real-3DQA} & \textbf{MSQA(ScanNet)} \\
\cmidrule(lr){3-3}\cmidrule(lr){4-4}\cmidrule(lr){5-5}
& & EM$\uparrow$ & EM$\uparrow$ & EM$\uparrow$ \\
\midrule
\multirow{2}{*}{\setBaselineWidths{53.11}{24.38}{25.76}\shortstack[l]{\textbf{Chat-Scene++}\\[-1pt]\cite{huang2026chat}}} & Baseline & 53.11 & 24.38 & 25.76 \\
 & + SelfRel-a2o & \alignedGain{\baselineSQAwidth}{54.86}{+1.75} & \alignedGain{\baselineRealwidth}{26.73}{+2.35} & \alignedGain{\baselineMSRwidth}{27.23}{+1.47} \\
\midrule
\multirow{2}{*}{\setBaselineWidths{54.95}{22.56}{26.77}\shortstack[l]{\textbf{Descrip3D}\\[-1pt]\cite{xue2026descrip3d}}} & Baseline & 54.95 & 22.56 & 26.77 \\
 & + SelfRel-a2o & \alignedGain{\baselineSQAwidth}{55.26}{+0.31} & \alignedGain{\baselineRealwidth}{23.97}{+1.41} & \alignedGain{\baselineMSRwidth}{29.13}{+2.36} \\
\midrule
\multirow{2}{*}{\setBaselineWidths{55.87}{30.17}{28.23}\shortstack[l]{\textbf{Robin3D}\\[-1pt]\cite{kang2025robin3d}}} & Baseline & 55.87 & 30.17 & 28.23 \\
 & + SelfRel-a2o & \alignedGain{\baselineSQAwidth}{57.68}{+1.81} & \alignedGain{\baselineRealwidth}{32.73}{+2.56} & \alignedGain{\baselineMSRwidth}{29.36}{+1.13} \\
\midrule
\multirow{2}{*}{\shortstack[l]{\textbf{Our}\\\textbf{backbone}}} & Baseline & 52.84 & 29.16 & 29.36 \\
 & + SelfRel-a2o & \alignedGain{\baselineMSRwidth}{56.77}{+3.93} & \alignedGain{\baselineMSRwidth}{32.53}{+3.37} & \alignedGain{\baselineMSRwidth}{31.82}{+2.46} \\
\bottomrule
\end{tabular*}
\end{table}

To test whether SelfRel-a2o is tied to our backbone or to ESQA, we attach it to Chat-Scene++~\cite{huang2026chat}, Descrip3D~\cite{xue2026descrip3d}, Robin3D~\cite{kang2025robin3d}, and our backbone, and compare each model with and without it. Models are fine-tuned on SQA3D and MSQA's ScanNet subset, and the SQA3D checkpoints are evaluated directly on the debiased test split of Real-3DQA. The geometry encoder stays frozen, and both settings use the same benchmark-provided ground-truth agent poses.

Table~\ref{tab:a2o_transfer} shows consistent EM gains of 0.31--3.93 points across all twelve model--benchmark combinations. SelfRel-a2o is thus applicable across object-level models and helps situated question answering beyond ESQA.

\begin{figure}[htbp]
  \centering
  \includegraphics[width=0.96\textwidth]{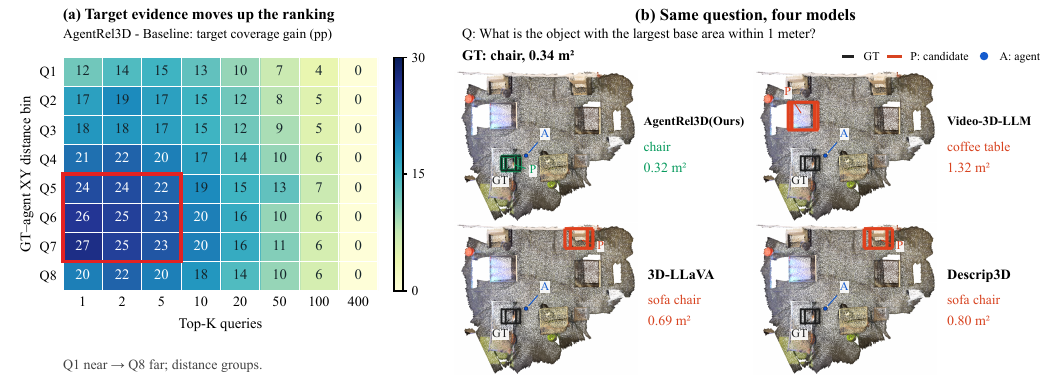}
  \caption{Agent-centric input evidence analysis. (a) Top-$K$ target-coverage gain (AgentRel3D minus baseline, pp) across eight GT--agent XY-distance quantiles, from near (Q1) to far (Q8) ($N=4{,}047$; IoU $\geq0.25$). (b) Four models answering the same size-comparison question in a ScanNet scene. GT: target; A: agent; P: top-ranked attribution-query box.}
  \label{fig:mechanism}
\end{figure}

\subsection{Ablation Studies}
\label{sec:ablation}

\paragraph{Geometry Learning Objectives.}
We separately remove the consistency loss $\mathcal{L}_{\mathrm{inv}}$ and the reconstruction loss $\mathcal{L}_{\mathrm{rec}}$ from pretraining and evaluate the resulting codes downstream.
As shown in \cref{tab:geom_ablation}, removing either objective lowers every grouped metric. Metric Acc@$\tau$ falls from 46.41\% to 35.18\% without $\mathcal{L}_{\mathrm{inv}}$ and to 29.48\% without $\mathcal{L}_{\mathrm{rec}}$, where metric NMAE also rises from 0.208 to 0.348. Both requirements of \cref{sec:geom_learning} are thus needed, and completeness contributes more.

\begin{table}[htbp]
\centering
\caption{Ablation of the geometric representation learning objectives
on ESQA. Accuracy scores are percentages. Best and second-best results
are highlighted in dark blue (bold) and light blue (underlined),
respectively.}
\label{tab:geom_ablation}

\footnotesize
\setlength{\tabcolsep}{2pt}
\renewcommand{\arraystretch}{1.12}

\begin{tabularx}{\columnwidth}{
    @{}l
    c
    *{4}{>{\centering\arraybackslash}X}
    @{}
}

\toprule
\multirow{2.5}{*}{\textbf{Variant}}
& \textbf{Perception}
& \multicolumn{2}{c}{\textbf{Metric}}
& \multicolumn{2}{c}{\textbf{Action}} \\

\cmidrule(lr){2-2}
\cmidrule(lr){3-4}
\cmidrule(lr){5-6}

& Acc$\uparrow$
& Acc@$\tau\uparrow$
& NMAE$\downarrow$
& Acc$\uparrow$
& Acc@$\tau\uparrow$ \\

\midrule

w/o $\mathcal{L}_{\mathrm{inv}}$
& \esqasecond{51.48}
& \esqasecond{35.18}
& \esqasecond{0.269}
& \esqasecond{80.57}
& \esqasecond{38.66} \\

w/o $\mathcal{L}_{\mathrm{rec}}$
& 43.29
& 29.48
& 0.348
& 79.40
& 37.02 \\

\midrule

\textbf{Full objective}
& \esqabest{61.70}
& \esqabest{46.41}
& \esqabest{0.208}
& \esqabest{85.06}
& \esqabest{55.37} \\

\bottomrule
\end{tabularx}
\end{table}

\paragraph{Downstream Geometric Feature Integration.}
\begin{table}[htbp]
\centering
\caption{Comparison of downstream geometric feature integration
strategies on ESQA. Accuracy scores are percentages.
Best and second-best results are highlighted in dark blue (bold)
and light blue (underlined), respectively.}
\label{tab:feature_integration}

\footnotesize
\setlength{\tabcolsep}{1.5pt}
\renewcommand{\arraystretch}{1.12}

\begin{tabularx}{\columnwidth}{
    @{}l
    c
    *{4}{>{\centering\arraybackslash}X}
    @{}
}

\toprule
\multirow{2.5}{*}{\textbf{Variant}}
& \textbf{Perception}
& \multicolumn{2}{c}{\textbf{Metric}}
& \multicolumn{2}{c}{\textbf{Action}} \\

\cmidrule(lr){2-2}
\cmidrule(lr){3-4}
\cmidrule(lr){5-6}

& Acc$\uparrow$
& Acc@$\tau\uparrow$
& NMAE$\downarrow$
& Acc$\uparrow$
& Acc@$\tau\uparrow$ \\

\midrule

Baseline
& 32.92
& 28.15
& 0.335
& 70.94
& 39.96 \\

Concatenation
& 60.06
& 44.54
& \esqasecond{0.225}
& 80.98
& \esqasecond{51.57} \\

Residual addition
& \esqasecond{61.07}
& \esqasecond{45.77}
& 0.289
& \esqasecond{84.63}
& 47.88 \\

\midrule

\textbf{FiLM (AgentRel3D)}
& \esqabest{61.70}
& \esqabest{46.41}
& \esqabest{0.208}
& \esqabest{85.06}
& \esqabest{55.37} \\

\bottomrule
\end{tabularx}
\end{table}
Using geometric representations learned with the full objective, we compare concatenation, residual addition, and query-wise FiLM modulation against our baseline.

All strategies improve over the baseline, and FiLM leads on all five grouped metrics (\cref{tab:feature_integration}). Residual addition improves action decisions over concatenation but lowers action Acc@$\tau$ (47.88\% versus 51.57\%). FiLM improves both, suggesting that geometry-conditioned scaling and shifting jointly support discrete and numerical predictions together.

\paragraph{Learned vs. Handcrafted Geometric Features.}
\begin{table}[htbp]
\centering
\caption{Learned and handcrafted geometric features for FiLM
conditioning on ESQA. Accuracy scores are percentages.
Best and second-best results are highlighted in dark blue (bold)
and light blue (underlined), respectively.}
\label{tab:analytic_geometry}

\footnotesize
\setlength{\tabcolsep}{1.5pt}
\renewcommand{\arraystretch}{1.12}

\begin{tabularx}{\columnwidth}{
    @{}l
    c
    *{4}{>{\centering\arraybackslash}X}
    @{}
}

\toprule
\multirow{2.5}{*}{\textbf{Variant}}
& \textbf{Perception}
& \multicolumn{2}{c}{\textbf{Metric}}
& \multicolumn{2}{c}{\textbf{Action}} \\

\cmidrule(lr){2-2}
\cmidrule(lr){3-4}
\cmidrule(lr){5-6}

& Acc$\uparrow$
& Acc@$\tau\uparrow$
& NMAE$\downarrow$
& Acc$\uparrow$
& Acc@$\tau\uparrow$ \\

\midrule

Rel-FiLM
& \esqasecond{60.90}
& \esqasecond{44.73}
& \esqasecond{0.227}
& \esqasecond{83.77}
& \esqasecond{54.66} \\

Rel-FiLM + Fourier
& 58.66
& 43.85
& 0.239
& 82.48
& 52.20 \\

\midrule

\textbf{AgentRel3D (Ours)}
& \esqabest{61.70}
& \esqabest{46.41}
& \esqabest{0.208}
& \esqabest{85.06}
& \esqabest{55.37} \\

\bottomrule
\end{tabularx}
\end{table}
We compare the learned codes with handcrafted features for query-wise FiLM modulation. Rel-FiLM maps the analytic descriptor
$\mathbf{r}_i=[d_i^{\mathrm{f}},d_i^{\mathrm{l}},d_i^{\mathrm{z}},
\cos\alpha_i,\sin\alpha_i,\cos(\eta_i-\phi),\sin(\eta_i-\phi)]$
to FiLM parameters, where the offsets are expressed in a yaw-aligned agent frame, and $\alpha_i$, $\eta_i$, and $\phi$ denote horizontal bearing, elevation, and agent pitch, respectively. Rel-FiLM + Fourier encodes the same descriptor with multi-frequency Fourier features~\cite{tancik2020fourier} before the FiLM mapping. Both are trained through downstream supervision without geometric pretraining.

\cref{tab:analytic_geometry} shows that the learned codes are better on all five grouped metrics, e.g., lower metric NMAE (0.208 versus 0.227) and higher action decision accuracy (85.06\% versus 83.77\%) than Rel-FiLM, while metric Acc@$\tau$ remains close. Together with the objective ablation, this suggests that self-supervised pretraining yields a more effective conditioning signal than a closed-form descriptor.

\subsection{Mechanistic Analysis of Object-Level Evidence}

On all 4,047 \textit{size\_comparison} validation QAs, we keep each trained checkpoint and its original answer fixed. We ablate the 400 input queries one by one by replacing each query's projected 3D and image features (after FiLM in AgentRel3D) with scene-level mean features, while keeping query slots and order unchanged. Queries are ranked by the drop in mean log-likelihood of the original answer-name tokens, without using ground truth.

Figure~\ref{fig:mechanism}(a) shows Top-$K$ target-coverage gains over eight GT--agent XY-distance quantiles, where coverage means at least one top-$K$ query overlaps the target box at IoU $\geq 0.25$. AgentRel3D raises Top-1 coverage by about 12--27 points and Top-5 by 15--23 points across distance groups; gains disappear at $K=400$, when both rankings include all candidates. Thus geometric conditioning promotes target-relevant queries in the attribution ranking, better aligning the evidence behind the model's answer with the target object. In \cref{fig:mechanism}(b), AgentRel3D identifies the chair and predicts $0.32\,\mathrm{m}^2$ (GT $0.34\,\mathrm{m}^2$), while the other three models answer coffee table or sofa chair with larger areas and top-ranked queries on other objects.

\subsection{Direct Transfer to Robot@Home2}

\begin{table}[htbp]
\centering
\caption{Direct transfer results on REAL-500 without target-dataset
fine-tuning. Accuracy scores are percentages.
Best and second-best results are highlighted in dark blue (bold)
and light blue (underlined), respectively.}
\label{tab:robot_home}

\footnotesize
\setlength{\tabcolsep}{1.5pt}
\renewcommand{\arraystretch}{1.0}

\begin{tabularx}{\columnwidth}{
    @{}l
    c
    *{4}{>{\centering\arraybackslash}X}
    @{}
}

\toprule
\multirow{2.5}{*}{\textbf{Model}}
& \textbf{Perception}
& \multicolumn{2}{c}{\textbf{Metric}}
& \multicolumn{2}{c}{\textbf{Action}} \\

\cmidrule(lr){2-2}
\cmidrule(lr){3-4}
\cmidrule(lr){5-6}

& Acc$\uparrow$
& Acc@$\tau\uparrow$
& NMAE$\downarrow$
& Acc$\uparrow$
& Acc@$\tau\uparrow$ \\

\midrule

Baseline
& \esqasecond{14.00}
& 14.56
& 0.481
& \esqasecond{61.77}
& 18.69 \\

GPT4Scene~\cite{qi2026gpt4scene}
& 10.00
& \esqasecond{20.56}
& \esqasecond{0.415}
& 54.80
& 20.53 \\

Robin3D~\cite{kang2025robin3d}
& 11.00
& 13.50
& 0.498
& 53.60
& \esqasecond{22.40} \\

\midrule

\textbf{AgentRel3D (Ours)}
& \esqabest{32.00}
& \esqabest{33.35}
& \esqabest{0.346}
& \esqabest{75.22}
& \esqabest{39.73} \\

\bottomrule
\end{tabularx}
\end{table}

We evaluate ESQA-trained models on the REAL-500 (\cref{sec:real500}) without target-scene fine-tuning. AgentRel3D leads on all five grouped metrics (\cref{tab:robot_home}), reaching 32.00\% perception accuracy, 33.35\% metric Acc@$\tau$, and 75.22\% action decision accuracy. Lower performance than on ESQA may reflect incomplete robot-captured point clouds and bounding-box rather than point-wise instance annotations, which introduce uncertainty into object extents and reference answers.

\section{Conclusion}
\label{sec:conclusion}

Judging whether an action is safe for a physical agent requires spatial reasoning that is both metric and situated in the agent's pose and body. We introduced ESQA, a benchmark that poses such questions across situated perception, metric reasoning, and action-oriented geometric assessment, and SelfRel-a2o, which learns agent--object geometry through self-supervision and injects it into object features. Experiments show gains on ESQA, on existing situated QA benchmarks across object-level models, and on robot-captured scenes without fine-tuning. Our evaluation remains question-answering based and does not assess closed-loop execution; future work will explore richer agent configurations and interactive embodied tasks.

\FloatBarrier

\section*{LLM Usage Statement}

ChatGPT was used to polish the wording of author-written text, assist with figure composition, and locate relevant literature. The authors take full responsibility for all submitted content.

{\small
\bibliographystyle{ieeenat_fullname}
\bibliography{references}
}

\clearpage
\section*{Supplementary Material}
\addcontentsline{toc}{section}{Supplementary Material}
\suppressfloats[t]
\appendix
\begingroup
\graphicspath{{supplementary/}}
\setlist[itemize]{leftmargin=*,itemsep=1pt,topsep=2pt}
\setlist[enumerate]{leftmargin=*,itemsep=1pt,topsep=2pt}
\renewcommand{\floatpagefraction}{0.5}

\section{Upstream Object-Level Feature Extraction}
\label{sec:supp_extractors}
AgentRel3D uses a frozen upstream extractor.
The 3D branch is a CompetitorFormer~\cite{wang2026competitorformer} trained with CLASP~\cite{chen2024grounded}; the image branch is mask-pooled DINOv2~\cite{oquab2024dinov}.
SelfRel-a2o reads the resulting centers and modulates the cached visual features.
The ablated baseline uses the same caches without SelfRel-a2o.

\subsection{Query slots and caches}
CompetitorFormer caches $N_q=400$ queries per ScanNet~\cite{dai2017scannet} scene.
Downstream training, evaluation, and the mechanistic attribution analysis use the same budget, $N_{\mathrm{obj}}=400$ (\texttt{max\_obj\_num}).
A slot is valid when its decoded mask still contains at least one point after score filtering, so its center is defined.
Scenes with fewer such queries are padded to $400$; padded slots have the mask off.
Each valid slot $i$ stores $(\mathbf{e}_i^{\mathrm{3D}},\mathbf{e}_i^{\mathrm{img}},\mathbf{c}_i)$, where $\mathbf{c}_i\in\mathbb{R}^3$ is the mask-derived center.
The language model still receives all $400$ positions.
Padded slots are excluded from SelfRel-a2o losses through $N_{\mathrm{valid}}$, and they do not receive FiLM.

After CLASP and DINOv2 pooling we dump per-scene tensors once (\texttt{*\_clasp\_feats.pt}, \texttt{*\_clasp\_\{train,val\}\_attributes.pt}, \texttt{*\_clasp\_videofeats.pt}) and never back-propagate into either encoder.
Before the multimodal projector, 3D features are mapped to $d_{\mathrm{3D}}=256$ (\texttt{input\_dim}) and image features are stored at $d_{\mathrm{img}}=1024$ (\texttt{img\_input\_dim}).

\subsection{CompetitorFormer forward pass}
We keep the sparse-convolution backbone, query decoder, Query Competition Layer, relative-relationship encoding, and rank cross-attention as specified in~\cite{wang2026competitorformer}.
CLASP training and freezing are in the next subsection.
The forward pass for one scene is Algorithm~\ref{alg:competitorformer}.
The center of a kept query is the mean of the points inside its decoded mask.

\begin{algorithm}[htbp]
\caption{CompetitorFormer forward for one ScanNet scene}
\label{alg:competitorformer}
\small
\begin{algorithmic}[1]
\Require Point cloud $P=\{(\mathbf{x}_j,\mathbf{f}_j)\}$, query bank $N_q$
\Ensure Features $\{\mathbf{e}_i^{\mathrm{3D}}\}$, masks $\{M_i\}$, centers $\{\mathbf{c}_i\}$
\State $\mathcal{F} \gets \textsc{SparseConvBackbone}(P)$
\State $Q^{(0)} \gets$ learnable instance queries
\For{decoder layer $\ell=1,\dots,L$}
  \State $Q^{(\ell-1)} \gets \textsc{QueryCompetitionLayer}(Q^{(\ell-1)})$
  \State $Q^{(\ell-1)} \gets \textsc{SelfAttnWithRelEnc}(Q^{(\ell-1)})$
  \State $Q^{(\ell)} \gets \textsc{RankCrossAttn}(Q^{(\ell-1)},\mathcal{F})$
\EndFor
\State Predict scores / mask embeddings; decode masks $\{M_i\}$
\State Keep top queries; $\mathbf{e}_i^{\mathrm{3D}}\!\leftarrow\!Q_i^{(L)}$
\State $\mathbf{c}_i\!\leftarrow\!\mathrm{mean}(\{\mathbf{x}_j:j\in M_i\})$
\State \Return $\{\mathbf{e}_i^{\mathrm{3D}}, M_i, \mathbf{c}_i\}$
\end{algorithmic}
\end{algorithm}

\subsection{CLASP training}
We train CompetitorFormer with the CLASP method~\cite{chen2024grounded}.
The sparse-convolution backbone, query decoder, Query Competition Layer, relative-relationship encoding, and rank cross-attention stay as published in~\cite{wang2026competitorformer}.
CLASP supplies the supervision attached to this query bank.

Each decoder query is a learnable slot. The bank has $N_q=400$ slots, the same budget cached for downstream training.
On the decoder outputs we use two CLASP pathways.
The text pathway projects each query feature $\mathbf{e}_i^{\mathrm{3D}}$ into the phrase-embedding space.
Phrase embeddings come from the text encoder in the CLASP design.
The mask pathway reads the point-wise mask decoded for that query.
The center of a kept query remains the mean of the points inside its mask.

Each example pairs a ScanNet scene with grounded text that links noun phrases to one or more object IDs, using the automatically curated captions and converted human annotations of~\cite{chen2024grounded}.
For phrase $t_k$ with object-ID set $\mathcal{Y}_k$, the contrastive term uses temperature $\eta{=}0.1$,
\[
S_{\mathrm{text}}[k,i]=\langle T_k, Q_{\mathrm{text},i}\rangle/\eta,
\]
and matches the phrase to its queries.
The mask term assigns queries to ground-truth instance masks by bipartite matching and supervises the predicted masks.
The optimized objective is $\mathcal{L}_{\mathrm{text}}+\mathcal{L}_{\mathrm{mask}}$, applied to CompetitorFormer and the text-space projection.
One step is Algorithm~\ref{alg:clasp}.

We follow the official CLASP training recipe.
The bank is initialized from the public CompetitorFormer ScanNet checkpoint and trained for 200 epochs on four A100 GPUs with 5 scenes per GPU.
Optimization uses AdamW with learning rate $10^{-4}$ under a OneCycle schedule, weight decay $10^{-4}$, and gradient-norm clipping $0.1$.
Query labels are supervised by a classification loss, and predicted masks by a mask loss and a Dice loss; the Hungarian matcher uses costs $2$, $5$, and $2$ for class, mask, and Dice.

After this training the encoder is frozen, and its features, masks, and centers are cached for every later stage.

\begin{algorithm}[t]
\caption{CLASP training step (CompetitorFormer backbone)}
\label{alg:clasp}
\small
\begin{algorithmic}[1]
\Require Scene $P$, grounded caption, text encoder $\mathcal{T}$
\State $\{\mathbf{e}_i^{\mathrm{3D}}, M_i, \mathbf{c}_i\} \gets \textsc{CompetitorFormer}(P)$
\State Extract phrases $\{t_k\}$ and object-ID sets $\{\mathcal{Y}_k\}$
\State $T \gets \mathcal{T}(\{t_k\})$
\State Map $\{\mathbf{e}_i^{\mathrm{3D}}\}$ to text-space $Q_{\mathrm{text}}$
\State $S_{\mathrm{text}}[k,i] \gets \langle T_k, Q_{\mathrm{text},i}\rangle / \eta$
\State $\mathcal{L}_{\mathrm{text}} \gets$ contrastive loss on $S_{\mathrm{text}}$ vs.\ $\{\mathcal{Y}_k\}$
\State Match queries to GT masks; $\mathcal{L}_{\mathrm{mask}} \gets$ mask loss
\State Update CompetitorFormer (+ heads) w/ $\mathcal{L}_{\mathrm{text}}+\mathcal{L}_{\mathrm{mask}}$
\end{algorithmic}
\end{algorithm}

\subsection{Mask-pooled DINOv2}
The image branch is a frozen DINOv2~\cite{oquab2024dinov} ViT-L/14.
Patch tokens have width $1024$, and image tokens are enabled (\texttt{add\_img\_token}${}=\mathrm{true}$).
Its weights are not updated during CLASP, SelfRel-a2o pretraining, or AgentRel3D fine-tuning.
For each query, the 3D mask is projected into the posed ScanNet views and overlapping patch features are pooled with visibility weights, as in Algorithm~\ref{alg:dinov2}.

\begin{algorithm}[t]
\caption{Mask-pooled DINOv2 features for one scene}
\label{alg:dinov2}
\small
\begin{algorithmic}[1]
\Require Views $\{I_v\}$, cameras $\{K_v,R_v,t_v\}$, masks $\{M_i\}$, DINOv2 $\Phi$
\Ensure Image features $\{\mathbf{e}_i^{\mathrm{img}}\}$
\For{each view $v$}
  \State $F_v \gets \Phi(I_v)$ \Comment{patch tokens, width $1024$}
\EndFor
\For{each query $i$ with mask $M_i$}
  \For{each view $v$}
    \State $\Pi_{i,v} \gets$ project $M_i$; rasterize to patch mask
    \If{$|\Pi_{i,v}|=0$} \State skip view $v$
    \Else
      \State $\mathbf{e}_{i,v}^{\mathrm{img}} \gets \mathrm{mean}\{F_v[p]: p\in\Pi_{i,v}\}$
      \State $w_{i,v} \gets$ visibility / area weight of $\Pi_{i,v}$
    \EndIf
  \EndFor
  \State Normalize $\{w_{i,v}\}$; $\mathbf{e}_i^{\mathrm{img}} \gets \sum_v w_{i,v}\mathbf{e}_{i,v}^{\mathrm{img}}$
\EndFor
\State \Return $\{\mathbf{e}_i^{\mathrm{img}}\}$
\end{algorithmic}
\end{algorithm}

\section{SelfRel-a2o Implementation Details}
\label{sec:supp_selfrel}
The geometry encoder, counterfactual consistency, pose-conditioned reconstruction, VICReg-style regularizers, and query-wise FiLM follow the main paper.
Widths and numerical choices used in our runs:
\begin{itemize}
  \item pose input \texttt{pose\_in\_dim}${}=7$ (position plus sine--cosine yaw and pitch);
  \item hidden size $d_h=128$ (\texttt{geom\_hidden\_dim}); relational code size $d_z=32$ (\texttt{geom\_code\_dim});
  \item after pretraining the decoder is discarded and the geometry encoder is frozen (\texttt{freeze\_geom\_mixer}${}=\mathrm{true}$).
\end{itemize}
Reconstruction uses Smooth-L1 over all four source--target pairs $(v,u)\in\{1,2\}^2$, with a fixed coordinate scaling on the target centers.
Loss weights match the main-paper Implementation details.

For the handcrafted ablation, Rel-FiLM feeds the yaw-aligned descriptor
\[
\mathbf{r}_i
=
\bigl[
d^f_i,d^l_i,d^z_i,
\cos\alpha_i,\sin\alpha_i,
\cos(\eta_i-\phi),\sin(\eta_i-\phi)
\bigr]
\]
(\texttt{geom\_in\_dim}${}=7$) into the FiLM MLP.
Rel-FiLM + Fourier applies multi-frequency Fourier features~\cite{tancik2020fourier} to the same descriptor first.
Both variants use only downstream supervision.

\section{Language Model and Optimization}
\label{sec:supp_llm}
AgentRel3D uses Vicuna-7B-v1.5.
Sequence limits for the reported runs are \texttt{max\_txt\_len}${}=192$ and \texttt{max\_seq\_len}${}=2048$ with \texttt{strict\_seq\_length}${}=\mathrm{true}$.
Token packing, roles, and the system string are in Sec.~\ref{sec:supp_prompt}.

LoRA~\cite{hu2022lora} uses rank $r=16$, $\alpha=16$, dropout $0.05$, on \texttt{q\_proj}, \texttt{k\_proj}, \texttt{v\_proj}, \texttt{o\_proj}, \texttt{gate\_proj}, \texttt{up\_proj}, and \texttt{down\_proj}.
Token embeddings and the image projection head are trainable.
The upstream extractors and the pretrained geometry encoder stay frozen.
Geometry-pretraining schedule, optimizer, hardware, seed, and loss weights match the main paper.

Downstream, the 3-epoch schedule, peak learning rate $6.4\times10^{-4}$, and effective batch size $128$ match the main paper.
Every system in the main ESQA table is fine-tuned on the mixture in Table~\ref{tab:supp_finetune_data}.
The AgentRel3D run additionally uses
\begin{itemize}
  \item a cosine schedule with warmup fraction $0.1$ epoch;
  \item AdamW, $\beta=(0.9,0.999)$, weight decay $0.02$, gradient clipping $0.01$;
  \item beam search with \texttt{num\_beams}${}=5$ for the reported scores.
\end{itemize}

\paragraph{Sample-wise SelfRel-a2o routing.}
In the AgentRel3D run, SelfRel-a2o and FiLM are applied only to ESQA samples: numeric pose $\mathbf{s}$ enters the frozen geometry encoder and is not written into the user text (Sec.~\ref{sec:supp_prompt}).
Chat-Scene++ eleven-task samples skip that pathway.
Models trained without SelfRel-a2o receive the textual pose prefix on ESQA questions.

On the transfer benchmarks in the main paper, we freeze the same geometry encoder, apply FiLM to each backbone's native object tokens (Chat-Scene++, Descrip3D, Robin3D, and our backbone), and train only the FiLM, projection, and LoRA parameters.

\begin{table}[t]
\centering
\caption{Downstream fine-tuning mixture.
ESQA totals $170{,}251$ questions ($134{,}196$ train / $36{,}055$ val) over $1513$ ScanNet scenes.
Chat-Scene++ counts are the exact eleven-task training-annotation sizes (sum $329{,}388$).
Only the ESQA training split is mixed into fine-tuning; the validation split is held out.}
\label{tab:supp_finetune_data}
\footnotesize
\setlength{\tabcolsep}{3.5pt}
\begin{tabular}{@{}llp{4.6cm}r@{}}
\toprule
Split in mixture & Dataset / task & Source & \# samples \\
\midrule
\multirow{2}{*}{ESQA}
  & 11 ESQA tasks (train) & Our ESQA on ScanNet~\cite{dai2017scannet} & $134{,}196$ \\
  & 11 ESQA tasks (val; eval only) & Our ESQA on ScanNet & $36{,}055$ \\
\midrule
\multirow{11}{*}{Chat-Scene++}
  & ScanRefer & ScanRefer & $33{,}388$ \\
  & ScanRefer\_CoT & ScanRefer & $24{,}964$ \\
  & Multi3DRefer & Multi3DRefer & $39{,}044$ \\
  & Scan2Cap & Scan2Cap & $33{,}388$ \\
  & ScanQA & ScanQA & $26{,}123$ \\
  & ScanQA\_CoT & ScanQA & $23{,}402$ \\
  & SQA3D & SQA3D & $26{,}623$ \\
  & ObjAlign & ScanNet class labels & $25{,}715$ \\
  & Nr3DCaption & Nr3D captions & $28{,}948$ \\
  & ObjCaption & Grounded 3D-LLM & $24{,}486$ \\
  & SceneCaption & Grounded 3D-LLM & $43{,}307$ \\
\midrule
  & Chat-Scene++ subtotal & --- & $329{,}388$ \\
  & Mixture train total & ESQA train + Chat-Scene++ & $463{,}584$ \\
\bottomrule
\end{tabular}
\end{table}

\section{LLM Token Composition and System Prompt}
\label{sec:supp_prompt}
A training or evaluation instance is packed, in order, as
\texttt{[system]},
\texttt{[instruction]},
\texttt{USER:},
\texttt{[user text]},
\texttt{ASSISTANT:},
\texttt{[answer]},
\texttt{</s>}.
The instruction string contains \texttt{<REPLACE>}.
At that placeholder we splice \(N_{\mathrm{obj}}=400\) objects in order. Object \(i\) is three consecutive embeddings
\[
\bigl(\mathbf{e}_i^{\mathrm{id}},\, \mathbf{e}_i^{\mathrm{3D}},\, \mathbf{e}_i^{\mathrm{img}}\bigr),
\]
the object-identifier embedding (\texttt{use\_objid}${}=\mathrm{true}$) and the projected 3D and image features.
The prefix through \texttt{USER:} is cached and shared across samples.

\paragraph{Pose in the user text.}
With SelfRel-a2o, numeric pose $\mathbf{s}$ is not written into the user text; it enters only the frozen geometry encoder.
Without SelfRel-a2o, the ablated baseline and the compared systems prepend
\begin{quote}
\small
\texttt{The agent floor position is (x, y, z). The agent yaw is $\theta$ degrees, and the agent pitch is $\phi$ degrees.}
\end{quote}
Chat-Scene++ eleven-task samples use the same packing, without SelfRel-a2o and without ESQA pose text.

\subsection{System prompt}
The system string for the reported runs is:
\begin{quote}
\raggedright\footnotesize
You are an agent-centric 3D scene reasoning assistant.

Your task is to perform agent-centric metric reasoning and answer questions about objects and spatial relationships from the agent's perspective based on the provided 3D scene information and agent profile.

Direction convention:
\begin{itemize}[leftmargin=1.2em,itemsep=0pt,topsep=2pt]
  \item 0.00 degrees represents the agent's forward direction.
  \item Positive angles indicate directions to the agent's left.
  \item Negative angles indicate directions to the agent's right.
  \item $\pm$180.00 degrees represents the direction behind the agent.
\end{itemize}
Provide answers according to the requested task and follow the specified output format.
\end{quote}
The instruction template, with object tokens spliced at \texttt{<REPLACE>}, is:
\begin{quote}
\raggedright\footnotesize
The conversation centers around an indoor scene. Object information: [\texttt{<REPLACE>}].
\end{quote}

\begin{figure}[t]
    \centering
    \includegraphics[width=1.0\linewidth,height=0.80\textheight,keepaspectratio]{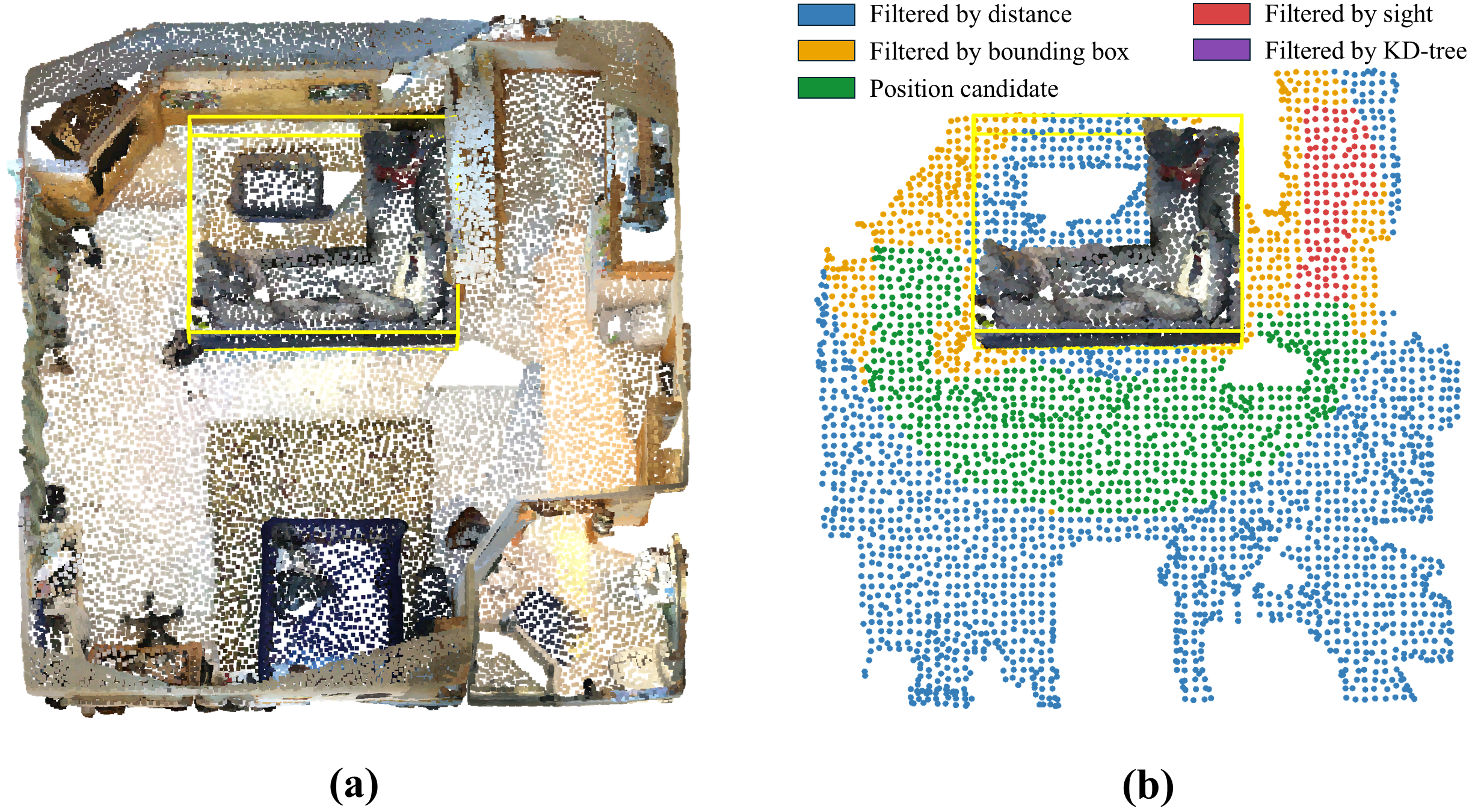}
    \caption{(a) Scene point cloud and target object. (b) Filtering and validation of candidate positions during position generation. In this example, all candidate points pass the KD-tree filter.}
    \label{fig:filter_vis}
\end{figure}
\label{sec:main_datasets}

\begin{figure}[t]
    \centering
    \includegraphics[width=1.0\linewidth,height=0.80\textheight,keepaspectratio]{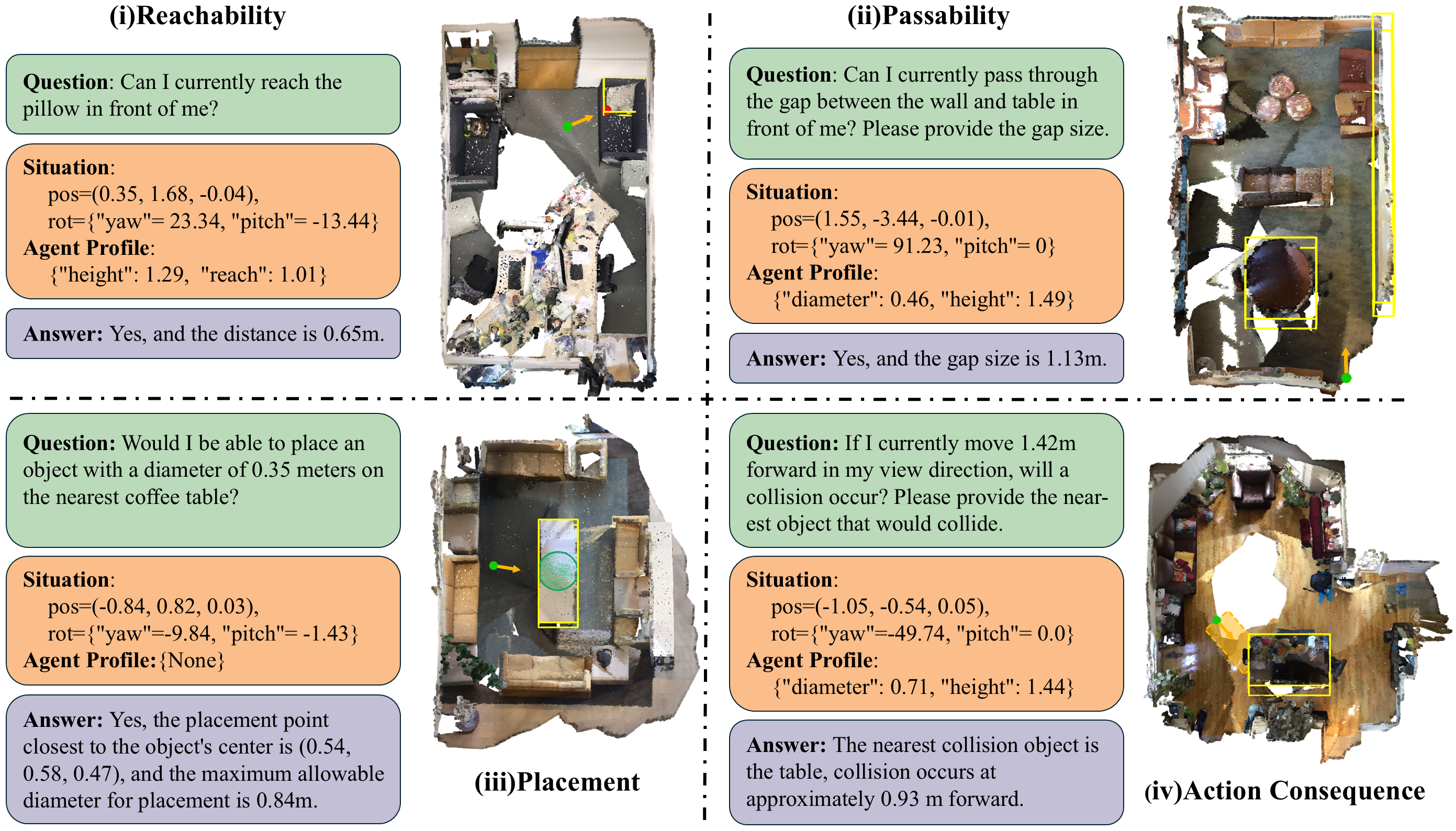}
    \caption{Representative examples from our ESQA dataset.}
    \label{fig:data_samples_1}
\end{figure}

\begin{figure}[t]
    \centering
    \includegraphics[width=1.0\linewidth,height=0.80\textheight,keepaspectratio]{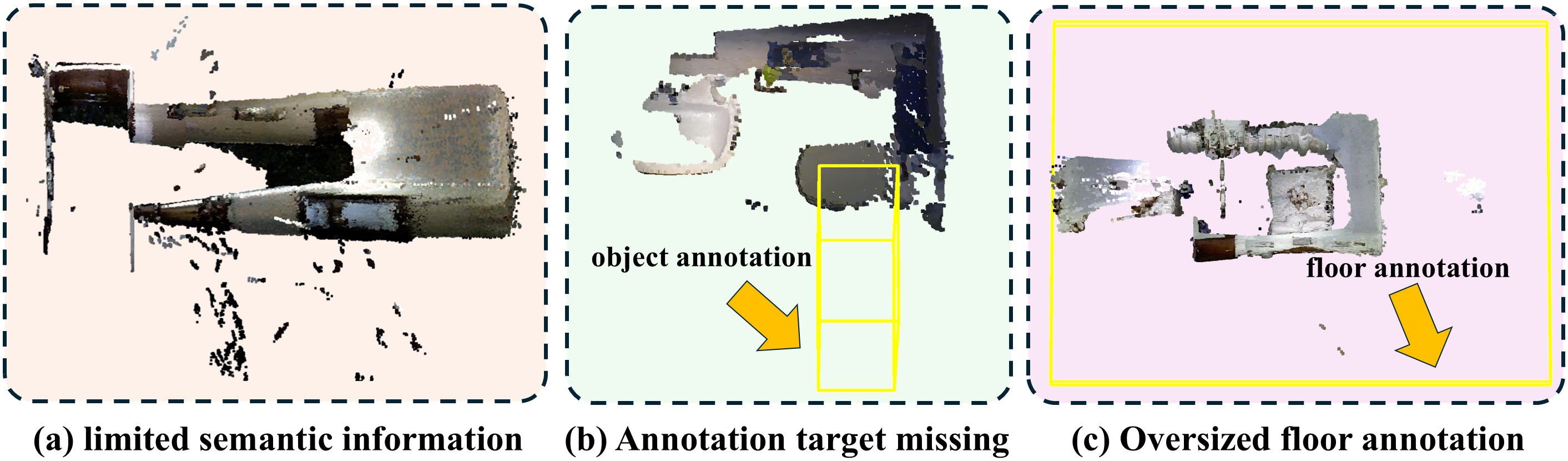}
    \caption{Examples of failure cases identified during manual scene selection. (a) limited semantic information (b) Annotation target missing. (c) Oversized floor annotation.}
    \label{fig:case}
\end{figure}

\begin{figure}[t]
    \centering
    \includegraphics[width=0.9\linewidth,height=0.80\textheight,keepaspectratio]{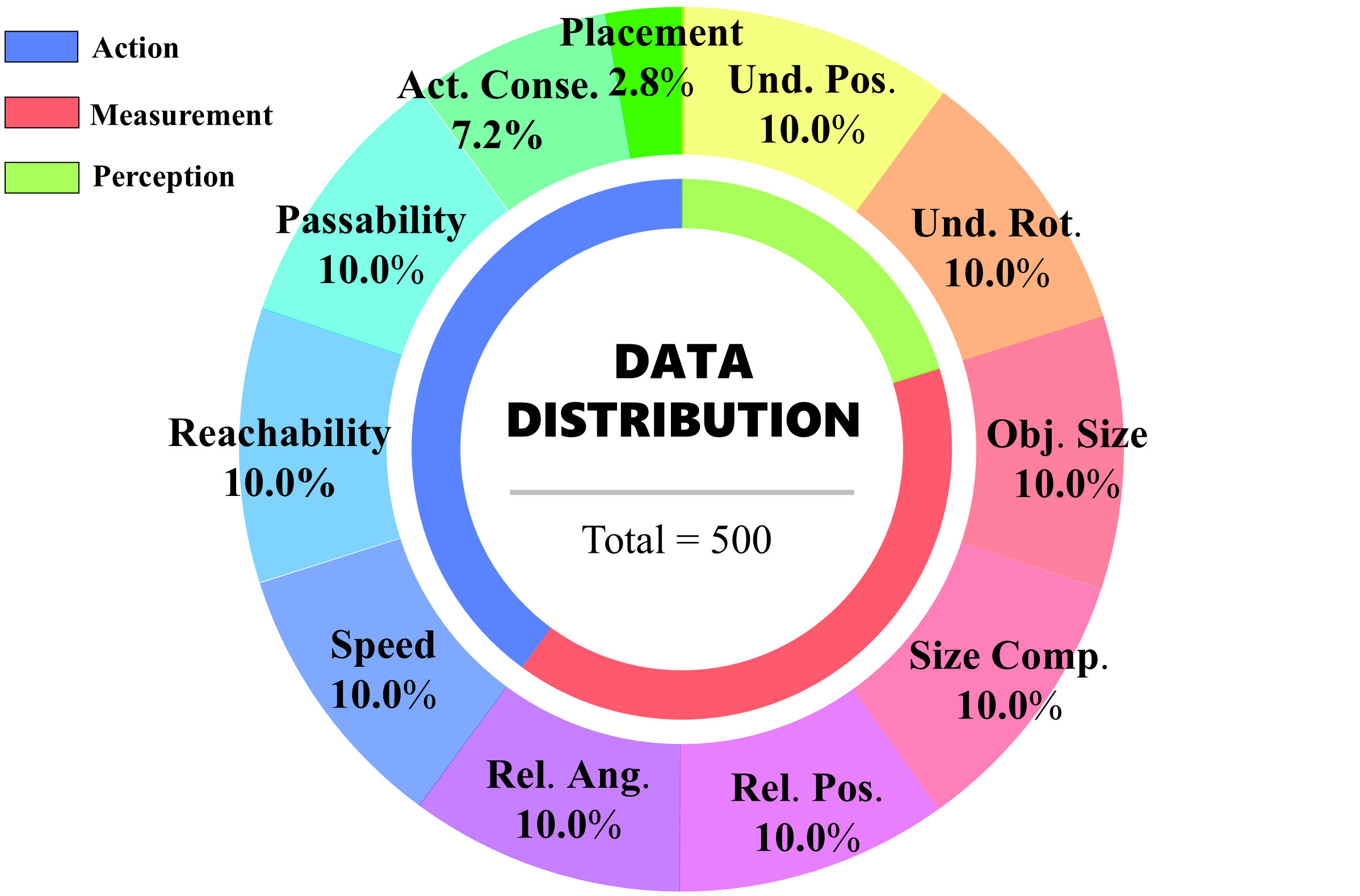}
    \caption{Distribution of samples across three task categories and eleven subtasks in the real-500 dataset.}
    \label{fig:data_distribution}
\end{figure}

\begin{figure}[t]
    \centering
    \includegraphics[width=1.0\linewidth,height=0.80\textheight,keepaspectratio]{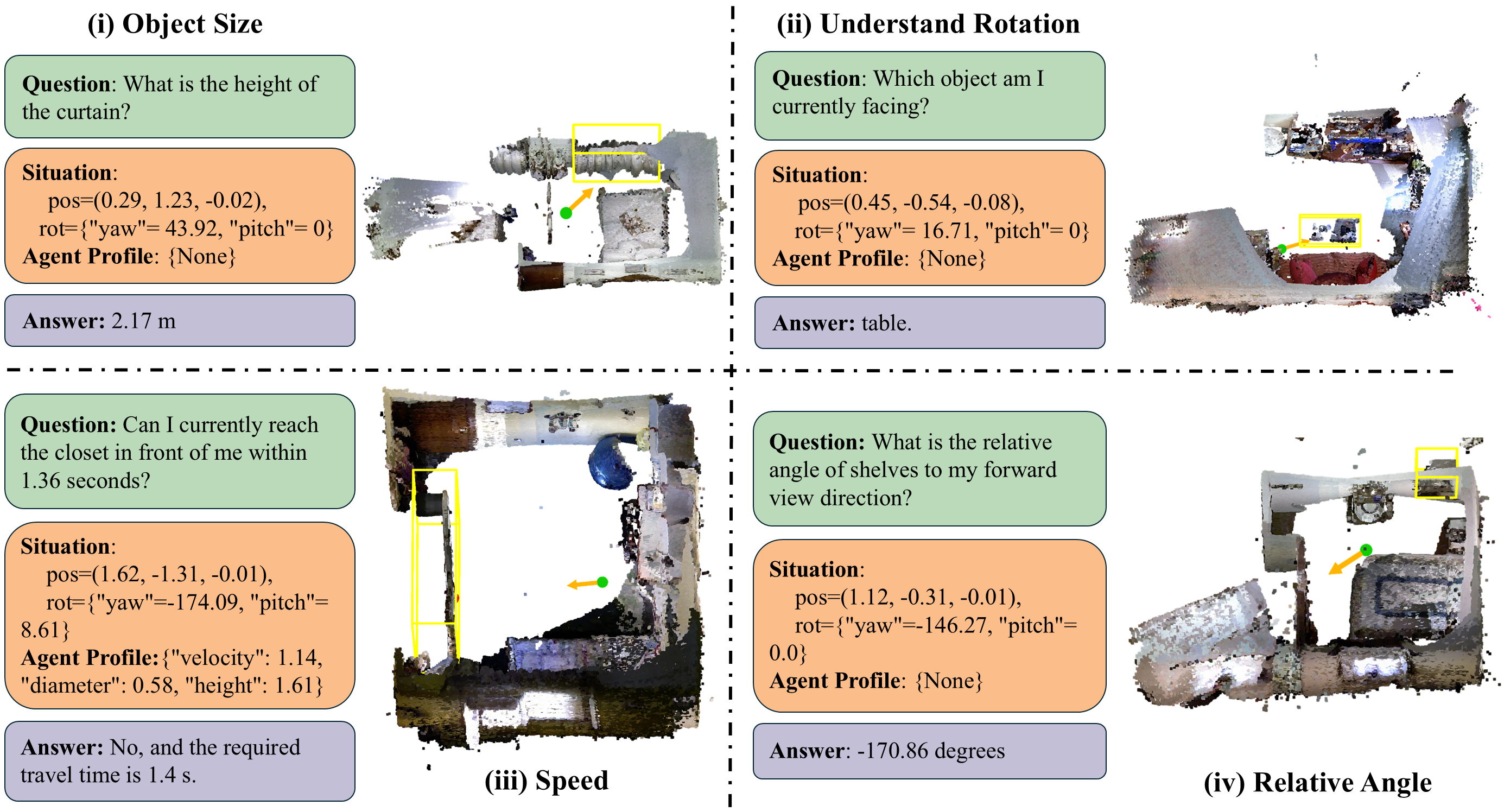}
    \caption{Representative examples from our real-500 dataset.}
    \label{fig:data_samples_2}
\end{figure}

\section{ESQA Benchmark}

\subsection{Position Generation.}
\label{sec:sit Generation}

We first sample candidate agent positions from the floor instances of each scene. To ensure the geometric feasibility of these positions, we apply a series of validity checks to filter the sampled candidates, as detailed below.

\noindent\textbf{Target distance filtering.}
When a question involves a specific target object, we further introduce a distance constraint to ensure that candidate agent positions are located within an appropriate range of the target. Specifically, depending on the question category, we constrain the distance between a candidate position and the center of the target object's bounding box to either 0.5--1.5 m or 1.5--3.0 m.

\noindent\textbf{Coarse bounding box-based collision filtering.}
We first use the scene annotations and their corresponding bounding boxes provided by ScanNet~\cite{dai2017scannet} to eliminate candidate positions that potentially collide with scene objects. During this process, the agent is approximated as an upright cylinder with a default diameter of 0.3 m and a height of 1.5 m. For each candidate position, we first check the horizontal overlap between the Agent and each bounding box. Specifically, we compute the absolute coordinate differences between the candidate position and the bounding box center along the $x$ and $y$ axes, and compare them against the sums of the corresponding bounding box half-extents and the agent radius. If the coordinate difference along either axis exceeds the corresponding threshold, the agent and the bounding box are considered non-overlapping along that axis. We then check their vertical overlap. If the top of the agent is below the bottom of the bounding box, or the top of the bounding box is below the bottom of the agent, they are considered non-overlapping along the vertical axis. A candidate position is discarded as a collision if the agent and the bounding box overlap in both the horizontal and vertical dimensions.

\noindent\textbf{KD-tree-based collision detection.}
To further determine whether a candidate position is occupied by obstacles in the scene, we perform point-cloud-based collision detection. Specifically, we construct a circumscribed sphere that fully encloses the agent's cylindrical volume, using the cylinder's geometric center as the sphere center. A KD-tree is then employed to perform spatial neighborhood queries and efficiently retrieve scene points that may lie inside the cylinder. If the number of retrieved candidate points is below a predefined threshold, the position is directly considered unoccupied. Otherwise, we perform an exact geometric test by evaluating the horizontal distance of each candidate point from the cylinder axis and its vertical position relative to the cylinder base. Points satisfying both the radial and vertical constraints are considered to lie inside the cylinder. Finally, we compare the number of points inside the cylinder against the predefined threshold. The candidate position is considered occupied if this number reaches or exceeds the threshold; otherwise, it is considered valid with respect to the occupancy constraint.

\noindent\textbf{Line-of-Sight checking.}
When line-of-sight verification is required, we determine whether an unobstructed line of sight exists between the agent's current position and the target object using a point-cloud-based spatial sampling strategy. First, we adjust the height of the starting position to match that of the target point, thereby constraining the checking path to the horizontal plane passing through the target. We then uniformly sample points along the line segment connecting the start and target positions, excluding the endpoints, and perform occlusion checks only at the intermediate samples. For each sampled point, a KD-tree is used to retrieve nearby scene points within a specified radius, set to half of the agent's diameter. To avoid interference from point-cloud observations near the target, samples within this radius of the target point are excluded from further checking. For the remaining samples, we compute the Euclidean distances between the nearby scene points and the corresponding sample point to determine whether any obstacle points lie within the checking radius. If such a point is found at any sampled location, the line of sight between the start and target positions is considered obstructed. Otherwise, the two positions are considered to have an unobstructed line of sight.

The above filtering process is illustrated in \cref{fig:filter_vis}.

\subsection{QA examples.} After generating the agent situations, we construct agent-centric metric spatial QA. To illustrate the question-answer format of the ESQA Benchmark and the metric spatial information assessed by each question, we present several representative QA examples in ~\cref{fig:data_samples_1}.

\section{Construction of the Real-500 Benchmark}
\label{sec:intro}
To evaluate the performance of our method on real-world robot-scanned point clouds, we construct the real-500 dataset based on Robot@Home2~\cite{ambrosio2023robot}. Robot@Home2 was collected by a mobile robot equipped with four RGB-D cameras and a 2D LiDAR scanner across five real-world apartments. Its point clouds reflect the challenges of real-world robotic perception, including incomplete scans and object occlusions. However, constructing QA annotations based on Robot@Home2 presents two main challenges. First, substantial geometric information is missing from the point clouds, resulting in incomplete object structures and sparse semantic information in some scenes. Second, Robot@Home2 does not provide point-level instance annotations, preventing us from directly generating position candidates through floor-based sampling, as done in ESQA. These challenges require extensive manual screening during dataset construction. The following sections detail the construction pipeline of real-500.

\subsection{Real-world Scene Selection}
\label{sec:scene_select}
To ensure that candidate scenes contain sufficient geometric information and reliable instance annotations, we manually assess each scene along the following three dimensions.

\noindent\textbf{Scene completeness.} We assess the geometric quality of each scene by examining the completeness of its point cloud and the structural integrity of individual objects. We also require each scene to contain a sufficient number and variety of objects to provide a rich semantic context.

\noindent\textbf{Object annotation coverage.} We examine whether annotated objects are present in the corresponding scene point clouds and assess the completeness of their geometric representations, identifying cases where annotated objects are missing or inadequately represented.

\noindent\textbf{Floor annotation quality.} Since position candidates are generated through sampling based on floor bounding boxes, we examine whether the annotated floor bounding boxes are close to the actual floor regions in each scene.

Examples of failure cases for these three evaluation dimensions are shown in ~\cref{fig:case}. We manually evaluate each scene and select candidate scenes. Ultimately, only scenes with sufficient semantic information and usable annotations are retained for subsequent QA construction, thereby reducing the impact of point cloud quality and scene annotation issues on QA generation.
\subsection{QA Quality Assessment}
\label{sec:anno_select}
After selecting candidate scenes and generating initial QA samples, we further conduct manual quality inspection to ensure the validity of the QA annotations. This process focuses on the following three aspects.

\noindent\textbf{Agent position validity.} We verify whether the agent positions in the QA samples are located within the corresponding scenes, ensuring that the positions underlying the spatial questions are valid.

\noindent\textbf{QA annotation reliability.} We verify the target objects and their bounding box annotations in the QA samples, checking whether the objects are present and sufficiently represented in the observed point clouds. Samples with missing objects or insufficient geometric information that result in incorrect QA annotations are removed from the dataset to improve benchmark quality.

\noindent\textbf{Duplicate removal.} We identify and remove exactly duplicated QA samples to avoid redundancy in the dataset.

Through the above quality control procedure, we obtain the real-500 dataset with reliable scene data and QA annotations.
\subsection{Dataset Statistics and Visualizations}
\label{sec:static_vis}

After scene selection and QA quality assessment, we construct the real-500 benchmark, which contains 500 QA samples and follows the same 11-category spatial reasoning task setting as ESQA. Nine categories contain 50 samples each, while the remaining two contain 36 and 14 samples, respectively. The distribution of samples across categories is illustrated in ~\cref{fig:data_distribution}, and representative QA examples are presented in ~\cref{fig:data_samples_2}. real-500 provides a benchmark for evaluating the situated spatial understanding and reasoning capabilities of models on real-world scene point clouds.
\clearpage
\endgroup

\end{document}